\documentclass{article}
\usepackage{iclr2027_conference,times}
\usepackage[T1]{fontenc}
\usepackage{lmodern}
\usepackage{booktabs,graphicx,amsmath,amssymb,array,tabularx,longtable}
\usepackage{microtype}
\usepackage{listings}
\usepackage{xcolor}
\usepackage{float}
\usepackage{placeins}
\usepackage{adjustbox}
\usepackage{xurl}
\usepackage[hidelinks]{hyperref}
\newcommand{\tool}[1]{\texttt{#1}}

\newcolumntype{P}[1]{>{\raggedright\arraybackslash}p{#1}}

\sf

\title{Observation-Guided Coordination of\\
Geometry and Local VLA Policies for\\
Long-Horizon Manipulation}
\author{\textbf{Huacong Xu, Guang Qi, Haobo Tan, Yunyi Ding}\\
\textbf{Lihong Wu, Shumeng Xia, Yuxuan Xi, Yitong Li}\thanks{Corresponding author.}\\
{\normalfont ZIONEER Robotics CO., LTD}}
\hypersetup{
  pdftitle={Observation-Guided Coordination of Geometry and Local VLA Policies for Long-Horizon Manipulation},
  pdfauthor={Huacong Xu, Guang Qi, Haobo Tan, Yunyi Ding, Lihong Wu, Shumeng Xia, Yuxuan Xi, Yitong Li}
}
\iclrfinalcopy
\begin{document}
\newcommand{\RCVLACallReduction}{15.5}
\newcommand{\RCControlStepReduction}{11.1}
\newcommand{\RCKZeroChecks}{6,731}
\newcommand{\RCKZeroMonitorEpisodes}{1,106}
\newcommand{\RCKZeroMissingUsage}{0}
\newcommand{\RCKZeroGeomShareSuccess}{65.72}
\newcommand{\RCKZeroVLAShareSuccess}{32.99}
\newcommand{\RCKZeroCompositeN}{588}
\newcommand{\RCKZeroCompositeGVG}{584}
\newcommand{\RCKZeroNeuralSteps}{496,813}
\newcommand{\RCKZeroOpeningSteps}{26,867}
\newcommand{\RCKZeroReplaced}{339}
\newcommand{\RCKTwoChecks}{6,211}
\newcommand{\RCKTwoMonitorEpisodes}{1,102}
\newcommand{\RCKTwoMissingUsage}{0}
\newcommand{\RCKTwoGeomShareSuccess}{69.72}
\newcommand{\RCKTwoVLAShareSuccess}{29.44}
\newcommand{\RCKTwoCompositeN}{796}
\newcommand{\RCKTwoCompositeGVG}{792}
\newcommand{\RCKTwoNeuralSteps}{414,655}
\newcommand{\RCKTwoOpeningSteps}{23,225}
\newcommand{\RCKTwoReplaced}{153}
\newcommand{\RCToolCalls}{308,370}
\newcommand{\RCEvents}{12,942}
\newcommand{\RCCILow}{13.67}
\newcommand{\RCCIHigh}{25.47}
\newcommand{\RCTaskGains}{40}
\newcommand{\RCTaskTies}{4}
\newcommand{\RCTaskLosses}{6}
\newcommand{\RCPairedN}{1,378}
\newcommand{\RCPairedNo}{928}
\newcommand{\RCPairedWith}{1,172}
\newcommand{\RCPairedDelta}{17.71}
\newcommand{\RCStableN}{1,049}
\newcommand{\RCStableNo}{701}
\newcommand{\RCStableWith}{891}
\newcommand{\RCStableDelta}{18.11}

\newcommand{\AstraSuccess}{1356}
\newcommand{\AstraSR}{90.40}
\newcommand{\AstraDelta}{10.53}
\newcommand{\AstraPairs}{1367}
\newcommand{\AstraEvents}{5632}
\newcommand{\AstraSteps}{982.00}
\newcommand{\AstraSeconds}{653.05}

\raggedbottom
\maketitle
\begin{abstract}
Combining geometric tools with vision-language-action (VLA) policies raises a
control question: when is there enough evidence to hand a locally manipulated
object to geometric transport, or to permit release?
Building on HexaShell, we retain one code-writing planner and its perception and motion tools, and we introduce a stateful execution harness for local VLA and observation-guided handoffs.
The full workflow connects initial target localization, geometric preparation, VLA contact and extraction, visual review, geometric transport, local placement, and planner verification.
A Monitor inside the VLA tool distinguishes settled capture from
verified extraction; release approval is followed by explicit gripper-opening
completion and inspection of actual support. Position memory and adapted task
skills supply persistent context and execution guidance.
Our updated evaluation uses \tool{gpt-6.3-astra}, RGB-based stereo measurement,
and task skills only for seen tasks. Across 50 RoboCasa tasks and 30 retained
episodes per task, it obtains $\AstraSR\%$ success: $96.11\%$ on atomic-seen,
$93.33\%$ on composite-seen, and $81.04\%$ on composite-unseen tasks.
The historical system with the same skill allocation obtains $79.87\%$;
the improvement remains $10.68$ points over $1,367$ identical-initial-state
pairs. This comparison changes the model, observation interface and atomic
reply budget, and therefore does not isolate a model upgrade.
Mean control steps decrease from $1,122.44$ to $982.00$, while episode time
and planner input tokens increase by $53.4\%$ and $92.3\%$.
We retain the earlier Astra skills study as separate evidence, report
43 error-triggered replacements in the new cohort, and distinguish
retained success from first-attempt reliability. The results characterize
the implemented execution workflow and its performance--compute tradeoff.
\end{abstract}
\section{Introduction}
Long-horizon manipulation requires more than selecting a plausible next action:
the agent must decide when a local operation has established enough progress
to hand control to another executor. A closed gripper need not hold the intended
object, and an opening command need not have completed before the arm retreats.
These transitions connect local contact behavior to the rest of the task.

We build on HexaShell~\citep{gao2026hexashell}, retaining its code-writing
planner, multiview perception, geometric measurement, and motion primitives.
The planner can delegate selected contact stages to a bounded local
vision-language-action (VLA) policy, while geometry handles preparation and
explicit spatial movement. An internal visual Monitor governs local handoffs:
pick separates candidate capture from extraction verification, and place
separates permission to release from completed gripper opening.
Position memory and prepared task skills support repeated decisions within
the same flat planning loop. The new component is a stateful execution harness
around the existing planner and policy: it retains local progress, gates
selected actions, and defines when an operation can hand control back.
An instruction-only policy wrapper does not supply these execution semantics.

VLA is the preferred executor for selected local contact stages, with geometry
providing prealignment, explicit transport, and fallback. The division remains
task dependent: a drawer stroke can be geometric, whereas an object transfer
alternates geometric approach, learned grasping, geometric transport, and
learned placement. We describe this complete workflow,
compare it stage by stage with native HexaShell, and explain the control
transitions and recovery paths.

The updated study covers 50 RoboCasa tasks with 30 retained trials per task.
With \tool{gpt-6.3-astra}, it succeeds in 90.40\% of episodes while supplying
adapted skills only for the 34 seen tasks; the 16 composite-unseen tasks
receive no task-specific notes and achieve 81.04\% success. We compare this
deployment with the historical system under the same skill allocation and
separately retain the earlier skills comparison (85.60\% with notes for all
tasks versus 66.13\% without them). The new deployment also changes visual
measurement, context handling and the atomic reply budget; it is a system
revision, not a controlled experiment on the model alone.

Our contributions are the stateful geometry--VLA execution harness, its staged
visual handoff mechanism, and an empirical account of task performance,
executor participation, and inference cost. The updated system uses fewer
control steps but more planner tokens and elapsed episode time than the
historical comparison. We keep physical-step accounting distinct from
tool-call wall time and model usage, and report the earlier executor-time
analysis under its original protocol. These measures describe complementary
responsibilities rather than a single executor-share number. The study evaluates
a working extension of HexaShell; it does not introduce a new VLA backbone or
claim universal superiority over geometric execution.

\section{Background}
Code as Policies~\citep{liang2022code} composes perception and control through
language-model-generated programs. HexaShell~\citep{gao2026hexashell} supplies
the direct foundation here: one planner uses visual measurement, geometric
motion, scene context, and optional task notes. Its native loop already
observes and checks outcomes. Table~\ref{tab:mechanisms} distinguishes inherited
capabilities from our changes to execution and handoff.

Language-guided manipulation also combines high-level decisions with lower-level
control in other ways. SayCan~\citep{ahn2022saycan} grounds skill selection in
language-model scores and learned affordance values. VoxPoser~\citep{huang2023voxposer}
composes spatial value maps for model-based trajectory planning. Our focus is
the execution boundary within a coding-agent workflow: geometric control and a
local learned policy alternate, with visual evidence governing selected grasp
and release transitions. We do not introduce a new skill-selection objective
or trajectory planner; the direct implementation comparison remains HexaShell.

RoboCasa365~\citep{robocasa365} provides household manipulation tasks involving
objects, articulated fixtures, and composite goals. Our local Xiaomi XR1
integration consumes three RGB views and robot state. The policy is an
existing executor, without new backbone training in this work. The Monitor
adds event-timed visual judgments inside its tool interface, while prepared
skills describe task-specific use of both geometric and learned actions.

\section{Method}
\label{sec:method}
We first describe the complete episode workflow, then compare corresponding
stages with native HexaShell, and finally explain the mechanisms that change
execution. The system has one code-writing planner. It selects both geometric
primitives and a local VLA tool; the Monitor operates inside the latter and
does not select tasks or introduce another planning hierarchy. The contribution
is an agentic execution harness around the existing planner and policy:
a stateful local runtime determines whether learned actions continue, a proposed
release is allowed, or control returns for inspection. This changes the
execution contract of a tool call, rather than only its language instruction.

\subsection{Overview: From Task Instruction to Verified Progress}
\label{sec:workflow}
\begin{figure}[t]
\centering
\includegraphics[width=\linewidth]{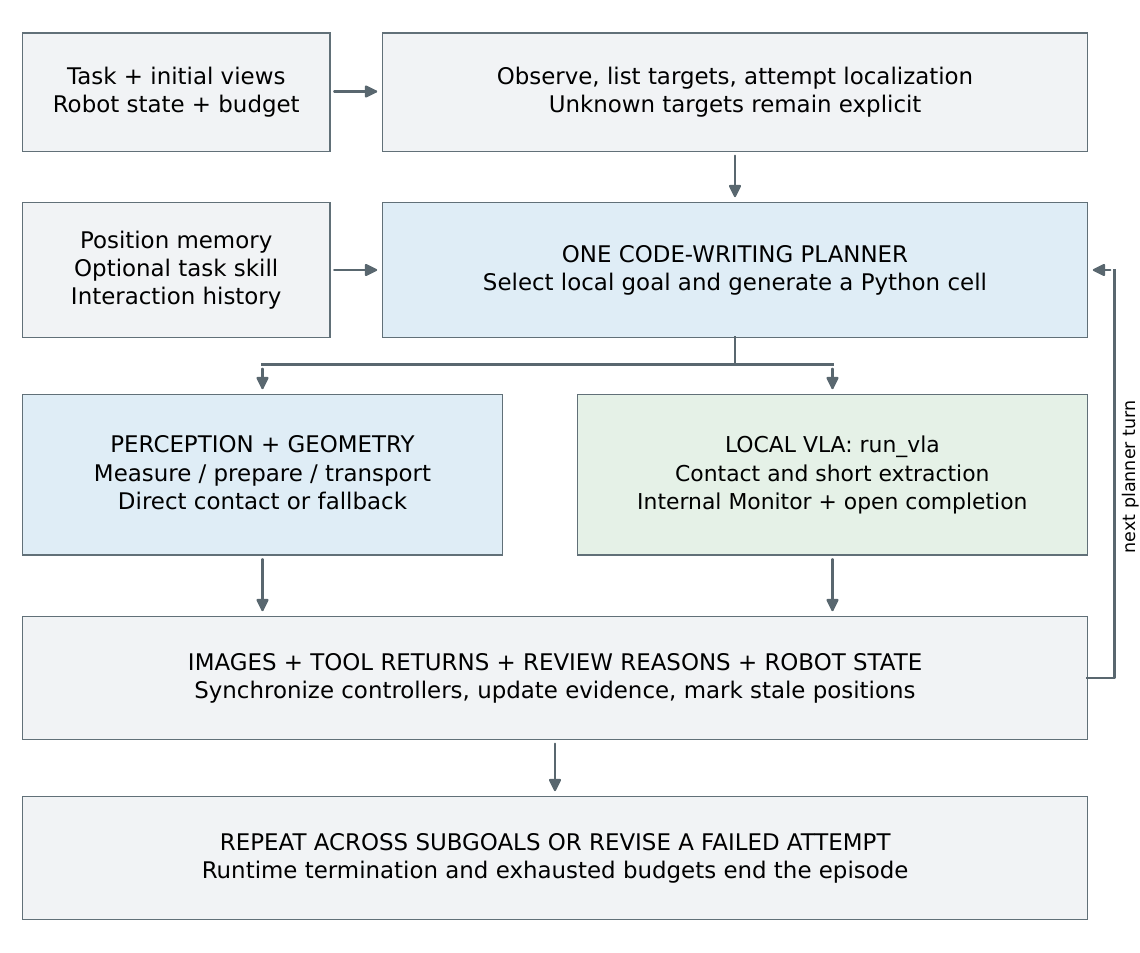}
\caption{Complete task loop. The single planner writes cells that select
perception, geometry, or bounded local VLA execution. The Monitor and opening
completion are internal to \tool{run\_vla}. Tool returns, images, and updated
memory support the next decision. The local sequence is a preferred protocol,
not a mandatory chain; not every VLA return interrupts a cell.
The central addition is the local execution runtime and its handoff conditions;
the code-writing planner and geometric foundation are inherited.}
\label{fig:architecture}
\end{figure}

An episode begins with a task instruction, camera observations, robot state,
available tools, and a finite execution budget. Optional task-specific skills
provide prepared notes; the current evaluation enables them only for seen
tasks. The planner uses these inputs to write Python cells,
observes their results, and revises subsequent cells. Figure~\ref{fig:architecture}
shows the complete loop; the following stages describe a typical object-transfer
subgoal within a longer task.

\paragraph{1. Establish the task context.}
The planner inspects the initial views and lists relevant objects, source and
destination surfaces or containers, and fixtures to operate. It submits these
through \tool{localize\_initial}. Visible targets undergo measurement; unavailable
ones remain unknown with their last evidence, if any. Motion is blocked until
localization has been attempted for the submitted list. This gate enforces an
attempt, not a complete task decomposition or successful localization. The
resulting catalog supplies stable references for later observations.

\paragraph{2. Choose the next goal and generate a cell.}
The planner combines the task, current evidence, prior returns, position memory,
and optional skills to select an immediate objective and generate executable
code. It may first search for a destination, open a cabinet, reposition the
base, or remeasure an occluded object. It is not required to commit to a fixed
episode-length action sequence. At turn $k$,
\begin{equation}
 c_k=\pi_{\mathrm{LM}}(g,o_k,q_k,\mathcal{M}_k,s_g,f_k,B_k;h_k),
\end{equation}
where $g$ is the task, $o_k$ the observations, $q_k$ robot state,
$\mathcal{M}_k$ memory, $s_g$ optional skill text, $f_k$ execution feedback,
$B_k$ remaining budget, and $h_k$ interaction history. Local intent is
communicated through code and tool arguments; no separate structured subgoal
planner is assumed.

\paragraph{3. Prepare the local operation geometrically.}
Fresh \tool{look/find/measure/to\_world} results guide \tool{goto/drive} toward a
useful starting configuration. The planner aligns the gripper and wrist view with
a reachable grasp region, an accessible rim, or a cabinet opening. For placement,
it aligns the held object with the destination rather than treating the
destination as a new grasp target. This preparation is chosen from perception
and task knowledge, not produced by an added automatic grasp-pose solver.

\paragraph{4. Execute contact and establish a grasp.}
The planner invokes a short-instruction VLA call for the local operation.
During pick, the tool first waits for settled closure and asks the visual
Monitor whether the correct target appears captured. A positive answer creates
a candidate, not a transport-ready grasp. VLA continues a bounded extraction;
a second visual judgment checks target identity, co-motion with the hand, and
clearance from the previous support. Verified extraction returns
\tool{grasp\_review}. Negative, unavailable, or unresolved evidence returns
control for review according to Section~\ref{sec:handoff}.

\paragraph{5. Inspect and transport.}
The execution protocol asks the planner to inspect the returned images before
using geometry to transport the object to a measured preplacement pose.
Intermediate views and remeasurement are available when clearance, object
retention, or destination state is uncertain. A \tool{grasp\_review} is a normal
tool return in the current host: it does not itself force another planner
request or prevent subsequent statements in the same cell. Inspection here
depends on the generated program following the protocol.

\paragraph{6. Approach the destination and complete release.}
VLA handles the local placement approach. When \tool{place} proposes opening,
the Monitor assesses readiness relative to the supplied local goal.
Approval enters a separate opening-completion phase, with zero arm, base, and
torso increments until the gripper is sufficiently open and stable.
\tool{release\_review} then interrupts the cell. The planner inspects independent
support and finger clearance before retreating; completed opening alone is not
evidence of successful placement.

\paragraph{7. Update context, recover, and continue.}
Tool feedback updates the available evidence and marks potentially moved objects
for remeasurement. The planner then continues the composite task, acquires more
views, adjusts its approach, retries within budget, or explicitly selects native
geometric contact tools. A cap or service failure is a stopping reason, not a
physical-success label. Geometric controller state is synchronized after VLA
execution so that the next controller starts from the measured robot state.
The process repeats until the runtime terminates the episode, the available
budget is exhausted, or execution cannot continue. Complete-task scoring is
distinct from all local review events; Section~\ref{sec:information} describes
the boundary between terminal evaluation and continuing policy decisions.

These stages are an execution protocol, not a mandatory chain for every task.
A door-opening call can bypass grasp/place checks, and a button press or
straight drawer motion can use geometry throughout. The implementation remains
a flat tool interface under the same planner.

\subsection{Framework Difference from Native HexaShell}
\label{sec:comparison}
Native HexaShell already observes, measures, acts, and checks results
\citep{gao2026hexashell}. The change is how local contact is executed and how
evidence controls the transition to the next executor. In the hybrid,
VLA is the preferred executor for selected contact operations; geometric
primitives prepare the scene-relative approach, move between contact stages,
and provide explicit fallback. Geometry remains available for direct solutions
such as straight drawer motion.
Table~\ref{tab:mechanisms} compares aligned stages, rather than attributing the
entire closed loop to this extension.

\begin{table}[!t]
\centering\small
\begin{tabularx}{\linewidth}{@{}P{.14\linewidth}XX@{}}
\toprule
Stage & Native HexaShell \citep{gao2026hexashell} & Our framework \\
\midrule
Plan and observe & One code-writing planner; multiview perception and geometric
measurement. & Same code-writing planning interface; current calibrated
measurements use RGB stereo. \\
Initialize & Observe/find/measure as chosen by the planner. &
Require a localization attempt on the submitted target list before motion;
retain unresolved entries. \\
Prepare & Geometric approach and task-specific pose selection. &
Same motion tools; explicitly prepare gripper, view, and clearance for a local
VLA attempt. \\
Contact and extract & Compose geometric motion, gripper commands, and primitives
such as \tool{rim\_pick/arc}. &
Prefer bounded VLA for selected contact stages. Pick uses candidate review,
VLA extraction, then extraction review. \\
Transport & Geometric movement with planner inspection. &
Same tools, used after the reviewed local grasp; synchronize controller state
when VLA returns. \\
Release and retreat & Geometric placement/release followed by planner checks. &
Local VLA approach; visual permission before opening; explicit opening
completion; planner support check before retreat. \\
Recover & Observe again and revise geometric actions or task strategy. &
Same planning loop, with explicit uncertain/review returns and a choice of
another VLA attempt or geometric fallback. \\
Retain context & Scene objects, dialogue history, and optional task notes. &
Add canonical position records and freshness rules; adapt task notes to
executor selection, checks, and handoffs. \\
\bottomrule
\end{tabularx}
\caption{Stage-by-stage comparison. \emph{Same} denotes inherited capabilities.
The native column describes the geometric execution route; the extension
column describes the integrated Monitor version. The historical contact-truth
hybrid is a third development condition, not the native baseline.}
\label{tab:mechanisms}
\end{table}
\FloatBarrier

A basic wrapper could forward a short instruction to a policy and return when
its step cap is reached. Here the runtime retains a capture candidate, collects
extraction evidence, can veto an opening action, completes approved opening,
and invalidates obsolete controller or object state at handoff. These mechanisms
are implemented inside the tool and host; task skills guide when to enter them.
They are the framework change beyond connecting an existing coding agent to
another action API.

Three concrete changes organize the rest of the method. First, the planner can
delegate selected local contact behavior to VLA while retaining explicit
spatial control. Second, the VLA tool evaluates stage-specific evidence before
yielding a grasp or completing an approved release. Third, controller and memory
updates preserve the meaning of feedback across these transitions. Task skills
describe how to compose the stages. Memory and skills support this coordination;
we do not claim a new VLA backbone, rewritten geometric motion algorithms, or
autonomous skill learning.

\subsection{Calibrated RGB Measurement}
\label{sec:stereo}
The updated deployment supplies geometric tools with estimated depth from
RGB, using the known camera calibration. The two agent-view images are
rectified and matched in both directions with OpenCV's semi-global block
matcher. A depth sample is retained only when reprojection into the other
camera agrees with its independently matched depth. Search-boundary,
robot-occluded and implausibly below-floor matches are discarded. Invalid
samples remain unavailable; this is a measurement front end, not an object
pose oracle or a new stereo-learning method.

The wrist view receives reprojected points measured by the stereo pair,
filtered by agreement with the wrist image's color and by local visibility.
It therefore cannot recover surfaces invisible to both agent-view cameras.
Robot masks are projected from robot geometry placed by its own joint
readings. At the wrist, a stereo point sufficiently in front of a projected
robot part can remain visible rather than being discarded by that mask.
Camera calibration, robot geometry and a known floor frame are assumed;
simulator-rendered depth and segmentation are not observation inputs.

The measurement interface distinguishes an object outline with no usable
depth from an object that was not visually found. It also warns when depth
covers only part of an outline, when the measured points may belong to a
background surface, or when a higher-scoring visual instance has no depth.
Feedback directs the planner to existing two-view point triangulation
(\tool{pair=}) or ray intersection with an explicitly supplied plane height
(\tool{z=}), where justified by the observations. A result from a visible
fragment need not estimate the full object's center or extent. The defaults
and unresolved stereo ambiguities are documented in
Appendix~\ref{app:implementationupdate}.

\subsection{Local VLA Execution and Geometric Support}
\label{sec:executors}
The default contact route delegates pick, rim grasp, final placement, and
selected articulated operations to VLA. Geometry establishes a useful start,
performs explicit transport, and supplies fallback after review. This is a
functional division: it does not require VLA to generate the majority of all
control steps. Calls, executed steps, and tool wall time are measured separately
in Section~\ref{sec:rc50results}.

The public interface adds a bounded call such as
\begin{lstlisting}[language=Python]
robot.run_vla(
    "pick up the bread",
    operation="pick",
    max_steps=320,
    base_clip=0.1,
)
\end{lstlisting}
The literal instruction conditions the VLA policy. The operation label
(\tool{pick}, \tool{place}, \tool{rim\_pick}, \tool{arc}, or
\tool{push\_arc}) selects local handling, and optional
target metadata can clarify the requested object. Neither field verifies target
identity. VLA receives three RGB views and robot state; it does not receive
the full position-memory table. The remaining episode horizon bounds the local
cap, and geometry, VLA, and explicit opening completion consume the same native
control-step budget.

\paragraph{Why divide execution this way?}
Geometric tools express an explicit waypoint or transport path using measured
spatial information. Local VLA can react to visual contact configurations without
requiring the planner to calculate every closing, extraction, or insertion
increment. Prealignment narrows the local problem presented to that policy;
returning to geometry after a reviewed grasp makes the subsequent destination
and movement explicit. This is a design rationale, not a demonstrated advantage
of every stage or a requirement to maximize VLA use.

Preparation is operation dependent. Hollow objects need an accessible edge;
cabinet contents need clearance through the opening; placement depends on the
held object's support or insertion relation. These rules are principally in
prompts and skills. They do not constitute automatic collision planning.
The \tool{base\_clip} setting limits action magnitude, not collision risk in
general. Native \tool{gripper/arc/push\_arc/rim\_pick} implementations remain
available, including direct geometric solutions where appropriate.

\paragraph{Alternation must preserve controller state.}
The geometric controller's hold pose and gripper state are synchronized to
measured state after local VLA execution. Changes in manual control, instruction,
or operation conditions invalidate the corresponding policy continuation.
Only eligible uninterrupted capped calls reuse a cached action chunk.
This prevents a later controller from simply resuming an obsolete target;
it does not prove that the object remains held. Physical evidence is checked
separately.

\subsection{Observation-Guided Stage Transitions}
\label{sec:handoff}
The Monitor is called inside \tool{run\_vla}; it adds no public primitive and
does not choose the next subtask. It evaluates chronological RGB evidence
against the literal local instruction and optional target label. A conceptual
input is
\begin{equation}
 E_t=(g_{\mathrm{local}},e_t,I_0,\{I_j\}_{j\in\mathcal{J}_t},I_t,q_t),
\end{equation}
with initial, retained intermediate, and current camera views, checkpoint
metadata $e_t$, and robot proprioception $q_t$. The adapter does not
automatically bind the instruction to a canonical memory target or intermediate
destination. Clear local wording is therefore important in composite tasks.
API validity, a positive or negative semantic judgment, and uncertainty remain
separate fields.

\paragraph{Grasp candidate versus verified extraction.}
Finger-width stability after an executed close command schedules the first
review. It asks whether the intended target is captured by opposing fingers;
remaining on a support does not alone invalidate a candidate. A positive answer
allows VLA to continue extraction in the same tool call.
The second review is scheduled by sustained end-effector displacement, with
a bounded timeout alternative. Successful handoff requires both the displacement
condition and positive visual evidence of correct-target capture, co-motion,
and clearance from the previous support:
\begin{equation}
 \mathrm{handoff}_{\mathrm{pick}}
 =D_t \land \mathrm{valid}_t \land V_{\mathrm{target},t}
 \land V_{\mathrm{co\text{-}motion},t}\land V_{\mathrm{clearance},t}.
\end{equation}
$D_t$ is a robot-motion condition, not a measurement of object motion.
The default displacement is 5\,cm sustained for five control steps, relative
to the end-effector position at closure-candidate onset. It allows horizontal
withdrawal from a cabinet. Timeout alone cannot authorize a grasp handoff.

The reason for two judgments is physical: closure can capture the wrong object,
touch without supporting it, or produce a candidate that is lost during
extraction. Deferring transport gives the visual reviewer evidence of the
transition from supported object to carried object. The second judgment distinguishes a supported capture candidate from
an object that appears to have moved with the hand.

\begin{figure}[t]
\centering
\includegraphics[width=\linewidth]{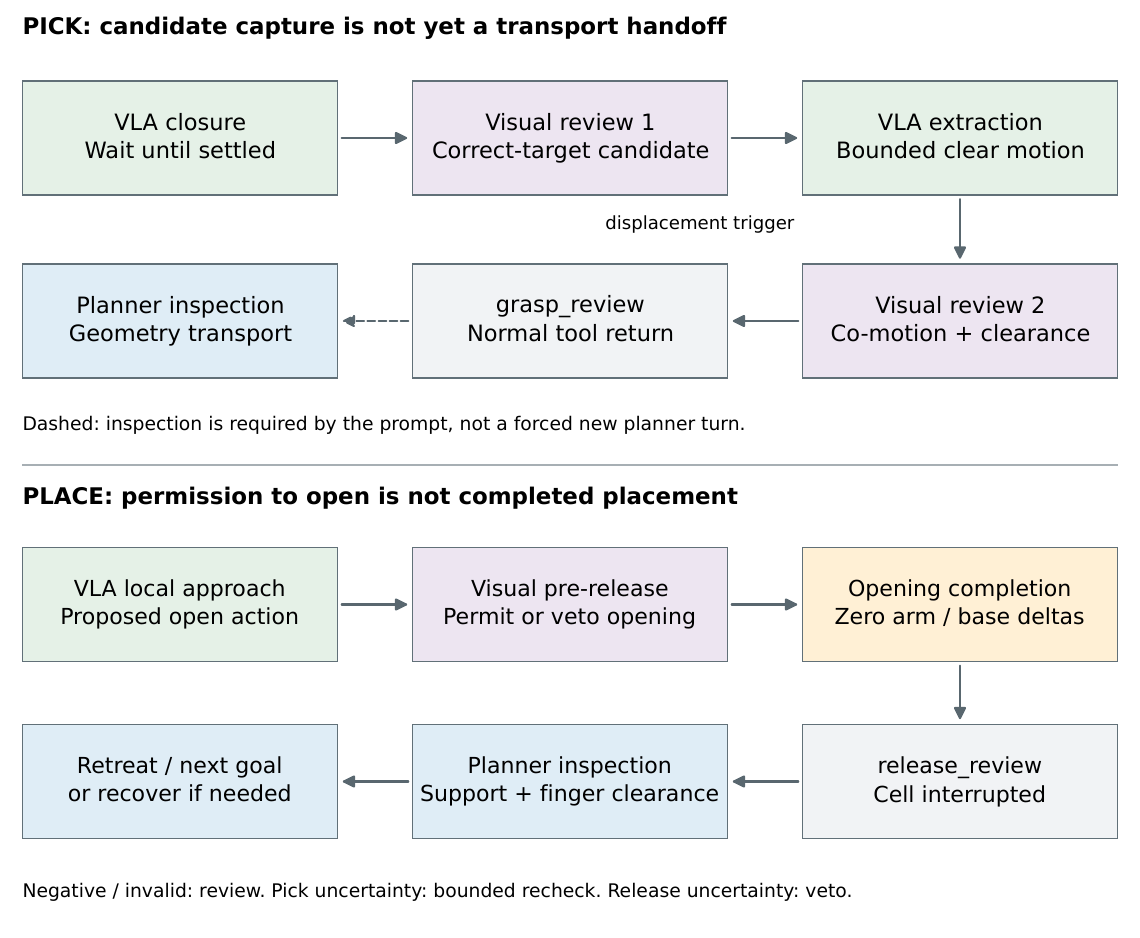}
\caption{Local handoff mechanisms inside \tool{run\_vla}.
Top: candidate capture permits VLA extraction; robot displacement schedules
visual verification before the normal grasp return.
Bottom: permission to release starts explicit stationary opening, and completed
opening interrupts the cell for planner review. Negative or unavailable evidence
requests review; pick uncertainty has a bounded recheck, whereas uncertain
release permission vetoes the proposed opening.}
\label{fig:handoff}
\end{figure}

\paragraph{Release permission versus completed opening.}
Only a proposed opening during \tool{place} requests a pre-release judgment.
A valid positive result authorizes an opening phase. Negative, uncertain, or
invalid results veto the pending action and yield \tool{monitor\_review}.
Approval does not immediately hand control to geometry: explicit
\tool{gripper\_completion} sends opening-only actions while arm, base, and
torso increments remain zero. Measured opening and stability must meet the
completion condition before \tool{release\_review}.

This separation addresses a different transition error: an authorized opening
command need not mean that the fingers have finished opening. Withdrawing too
soon may disturb the object. Opening completion checks the gripper, while
subsequent planner images check actual support and clearance. Neither a positive
pre-release judgment nor \tool{release\_review} alone establishes stable
placement.

\paragraph{Unknown evidence, return semantics, and exceptions.}
A clear negative or failed request yields review. Pick uncertainty permits
at most one bounded observation window, with a limited number of grasp
judgments; release uncertainty never grants opening permission.
Reopening during pick invalidates the old candidate rather than being treated
as placement. The grasp/place Monitor is bypassed for \tool{arc/push\_arc}, so
closing on a door handle does not end a continuing articulation operation.
\tool{rim\_pick} enters pick monitoring only with explicit pick/grasp/lift
language. Figure~\ref{fig:handoff} summarizes these paths; numerical defaults
and pseudocode are in Appendix~\ref{app:workflow}.

\begin{table}[t]
\centering\small
\begin{tabularx}{\linewidth}{@{}P{.22\linewidth}XX@{}}
\toprule
Return or state & Established meaning & Subsequent control \\
\midrule
Capture candidate & First visual check is positive. &
Stay inside VLA for extraction; not a transport authorization. \\
\tool{grasp\_review} & Displacement and extraction review pass. &
Normal tool return; the protocol asks for fresh inspection before transport. \\
\tool{monitor\_review} & Evidence or progress requires planner review. &
Interrupt cell; acquire evidence or change the attempt. \\
\tool{release\_review} & Approved opening has completed. &
Interrupt cell; check support and fingers before retreat. \\
\tool{cap/wall\_budget} & Local step/time allocation ended. &
Inspect actual progress; do not infer local success. \\
\bottomrule
\end{tabularx}
\caption{What each return authorizes. These are control semantics, not
independent physical-success labels.}
\label{tab:monitor}
\end{table}

\subsection{Persistent Context and Task Execution Guidance}
\label{sec:context}
Position memory and skills connect repeated local decisions to a composite
objective. We treat memory as shared Agent infrastructure, rather than an
independently claimed algorithmic contribution.

\paragraph{Remember evidence without treating it as current geometry.}
Each catalog entry records a canonical identity, name and role, associated
scene object, measured current position when fresh, last-seen position and
step, and warnings or review state. Coordinates use the initial base frame.
Motion makes a previous measurement historical; failed search preserves the
last observation. A projected surface or grasp point is not substituted for
an object-center estimate. The planner receives a bounded memory summary
with cell feedback, so it can recover a destination or earlier observation
without relying only on a long dialogue.

VLA movement marks old position evidence for review and clears obsolete
carried-object associations. Memory propagation cannot prove that an object
moved with the hand; that requires image evidence. The planner can use
last-seen coordinates to decide where to look, but should remeasure before
contact. Canonical IDs organize references without guaranteeing correct visual
association, and the initial target list can omit relevant objects.

\paragraph{Bound visual history and preserve execution state.}
The planner's image window retains the task-card start views and removes
old unpinned images when its count or byte budget is exceeded; removed
images become textual placeholders prompting fresh observation. Separately,
the runtime can compact a long dialogue into a summary while preserving
the system prompt, task card, Python variables and live robot/scene state.
It requests that summary with tool use disabled, then resumes ordinary
planning. This dialogue summary is distinct from the structured position
memory maintained by the host. If summarization fails, a bounded suffix of
recent reply/tool-result groups can be retained instead.
In the reported cohort, image trimming occurs in 1,074/1,500 episodes,
whereas dialogue compaction never triggers. We therefore report compaction
as an implemented safeguard, without attributing the observed gains to it.

\paragraph{Adapt task notes to the available executors.}
Original HexaShell skills already provide task conditions and geometric
recipes. Adapted notes retain useful task knowledge while specifying
prealignment, short local instructions, grasp/placement checks, geometric
transport, and fallback. This resolves a practical ambiguity when a native
recipe prescribes a complete geometric grasp but the general execution protocol
prefers VLA for that stage. Notes also retain direct geometric solutions for
appropriate tasks; they are not an unconditional VLA-first scheduler.

Disabling task skills leaves generic coordination prompts, initial localization,
and memory active. The current evaluation disables task-specific notes for
all composite-unseen tasks. The historical Monitor skills study compares
notes enabled or disabled across all 50 tasks while retaining its shared
workflow. Those comparisons evaluate a task-knowledge and execution-guidance
package; skills are prepared notes, not automatically learned programs.

\subsection{Worked Execution and Recovery}
\label{sec:worked}
Consider a bread-to-basket transfer within a longer task. The following sequence
is illustrative, not an additional measured success.
First, the planner inspects and localizes the bread, basket, and relevant
surfaces; if a target is not visible, it searches or changes view before
attempting contact. It measures a grasp region and geometrically aligns the
gripper. A local pick call closes around the bread, obtains a candidate
judgment, continues extraction, and requests the second review. On
\tool{grasp\_review}, the protocol asks for fresh inspection; geometry then
transports the bread to a measured pose near the basket. A local place call
approaches the basket. The proposed opening is reviewed, approved opening is
completed while other increments are held at zero, and the cell stops for
support inspection. The planner retreats and selects the next task step only
after examining the actual outcome.

The same workflow has explicit recovery branches. If the first check sees the
wrong object, the planner reobserves and changes the approach. If extraction is
uncertain, the local bounded recheck can collect additional motion evidence;
unresolved evidence returns for inspection rather than permitting transport.
If release is vetoed, the pending open action is not applied, allowing the
planner to inspect and reposition from the resulting robot state. If opening
completes but the object still lacks support, planner observation must detect
that condition and select recovery. There is no separate continuous slip or
post-release support detector in this version.

\begin{lstlisting}[language=Python,caption={Episode-level workflow. Helper names summarize existing responsibilities; they are not new public tools.}]
context = initialize(task, images, robot_state, skills)
attempt_localization(context.submitted_targets)
while runtime_active() and budget_remaining():
    inputs = assemble_context(
        task, fresh_views, robot_state,
        memory, skills, history, last_feedback,
    )
    cell = planner(inputs)
    # The cell selects perception, geometry, or run_vla.
    # run_vla owns local Monitor/completion transitions.
    feedback = execute_cell_until_return_or_interrupt(cell)
    refresh_state_and_memory(feedback)
    archive_inputs_code_outputs_and_images()
    # Normal grasp returns need inspection by protocol.
    # Release/review interrupts end the current cell.
    # The next planner turn chooses continuation/recovery.
\end{lstlisting}

This makes the intended distinction from native HexaShell concrete.
The outer code-writing and observation loop is retained; selected contact
segments now have a second executor and explicit evidence-dependent return
conditions. The planner still interprets the task, selects tools, and corrects
execution.

\subsection{Observation and Evaluation Boundary}
\label{sec:information}
The current Monitor experiments use the observation-based handoff route.
Local grasp and release decisions use chronological RGB evidence, the supplied
goal, and robot proprioception. Neither \tool{\_check\_grasp}, task-object-list
queries, nor ground-truth object poses establish a local grasp or authorize
release. Section~\ref{sec:stereo} describes the current RGB stereo path and
its calibration and robot-model assumptions; memory positions come from
visual measurement. The earlier Astra cohort used the inherited rendered
RGB-D measurement path and is identified separately in the experiments.

The evaluator records complete-task success and ends the episode. The host
raises the terminal stop before a completed call can return for further
execution, and the planner loop exits before another model request.
The current public VLA return also omits the former success/ok fields.
Task cards, continuation nudges and generic rules no longer instruct the
planner to infer task incompleteness merely because execution continues;
they instead request inspection against the task instruction and budget.
Terminal score metadata therefore does not select a subsequent grasp, release,
or recovery action. A local Monitor judgment, by contrast, can alter execution
while the episode continues. Position memory is initialized for each episode;
prepared skills are shared task knowledge, not accumulated cross-episode state.

Cells and planner turns preserve submitted context, code, tool arguments and
returns, images, and budgets. Monitor records additionally preserve checkpoint
inputs, structured judgments, raw replies, available usage, and request
attempts; per-step records distinguish VLA output from opening completion.
The method can therefore be inspected at the level of transitions and actuator
ownership. Section~\ref{sec:evaluation} specifies the evaluated conditions, and
Section~\ref{sec:rc50results} reports task outcomes, executor participation,
and cost. Local review events remain distinct from independent success labels.

\section{Experimental Setup}
\label{sec:evaluation}
\paragraph{Current cohort and task guidance.}
The December 2026 Astra 6.3 evaluation covers RC50: 18 atomic-seen,
16 composite-seen and 16 composite-unseen tasks. Each task has 30 retained
episodes, seeds 20--49, for 1,500 outcomes. Adapted task skills are enabled
for the 34 seen tasks and disabled for all 16 unseen tasks. Generic
coordination instructions, initial localization and within-episode memory
remain active in both cases. Saved settings, task-card flags, plans and the
presence of task-note sections in the actual prompts agree for all episodes;
none of the 480 unseen prompts contains that task-note section.

\paragraph{Model, observations and budgets.}
All planner configuration and sent-model fields record
\tool{gpt-6.3-astra}, with xhigh reasoning and at most 8,192 output tokens
per reply. All 5,632 saved Monitor events record the same model alias.
These are recorded service identifiers, not verified immutable backend
revisions. Episodes have a 7,200-second budget and at most 60 replies for
atomic tasks or 100 for composite tasks. VLA receives three RGB views and
robot state. Planner-side geometric measurements use depth estimated from
calibrated RGB stereo; the simulator observation path supplies neither
rendered depth nor segmentation. Robot self-masking uses its own joint
readings and model. Local handoff decisions use visual evidence and
proprioception; complete-task success is evaluator metadata at termination.

\paragraph{History-management configuration.}
All 1,500 saved settings use a 30-image upper threshold, a 20-image trimming
target and a 10,000,000-byte image-URI budget. The configured context budget
is 262,144 tokens, yielding a compaction trigger at 235,929 estimated tokens
with the 8,192-token reply ceiling. This is a runtime configuration, not a
verified statement of the serving model's actual maximum context. All
1,500 start-event thresholds match these settings. Result counters and
event logs agree that no dialogue compaction occurred; image-window
trimming removed 43,300 historical image entries across 1,074 episodes.
Appendix~\ref{app:implementationupdate} separates the two mechanisms.

\paragraph{Scenes and source versions.}
The cohort uses \tool{pretrain} scenes, pretrain object instances and the
local seeded reset. Geometry, VLA, recovery and gripper completion share
the native task horizon. The records associate 1,000 episodes with commit
\tool{80221b5} and 500 with \tool{bea9af2}. The diff between these commits
deletes the 16 unseen skill files and changes one ignore rule, without
changing the runtime implementation; unseen skills were disabled in both.
The containing directory was extended and merged after its initial ten-seed
batch, so its name and root commit file alone do not define the cohort.
Appendix~\ref{app:astra63} records the complete task counts and audit scope.

\paragraph{Historical comparisons.}
The earlier \tool{gpt-6-astra}/xhigh Monitor study has two full conditions:
K0 has no task notes and K2 has adapted notes for all 50 tasks, including
composite-unseen. Each has 1,500 retained episodes at seeds 20--49, with
40/100 atomic/composite replies. Its 39-trial extension overlaps these
records and is not an independent replication. We preserve these studies
as historical skills evidence in Appendix~\ref{app:historicalresults}.
For the cross-version comparison, we select historical K2 for seen tasks
and K0 for unseen tasks, matching the current skill allocation. This
historical aggregate is 1,198/1,500 (79.87\%); the all-task K2 aggregate
of 1,284/1,500 (85.60\%) is a different comparison.

The new deployment changes the model, calibrated visual-measurement path,
image window/context handling, seen-task notes and atomic reply budget.
It is therefore not a model-only or matched-runtime ablation. Identical
task/seed labels do not guarantee identical resets: only 1,367 cross-version
pairs have matching instruction, split, layout/style and initial qpos/qvel
bytes. We report that subset without treating it as removal of the remaining
configuration differences.

\paragraph{Retention and measurement.}
All 1,500 current records have complete recording status, unique planned
task/seed coverage and process exit code zero. Seven linked error-resume
jobs record 49 attempts and 43 distinct installed replacements, all planned
for \tool{error}; the replacements include 37 successes and six task
failures. We report the final retained outcomes, not first-attempt reliability.
Merge-time hash changes are accounted for by these resume records, but the
archive does not recover every overwritten attempt or its cost.

Costs average all retained successes and failures. Cached input is already
part of reported input, and reasoning usage is not added again to completion
tokens. Monitor usage is accounted for separately. Tool-step accounting
reconciles each public call's step increment with the episode total; steps
inside the VLA interface include its explicit opening-completion actions.
Overall success pools episodes and equals the mean of the 50 task rates;
it is not the unweighted mean of the three differently sized task groups.
No new model or simulator evaluations were launched for this reanalysis.

\section{Results}
\label{sec:rc50results}
\subsection{Current Task Performance}
\label{sec:taskperformance}
\begin{table}[t]
\centering\small
\caption{Current Astra 6.3 results and historical Astra results with the same skill allocation: skills on for seen tasks, off for unseen tasks. Each task has 30 retained trials. Code, observation interfaces and atomic reply budgets differ; this is a system-version comparison.}
\label{tab:astra63results}
\begin{tabular}{lrrrr}
\toprule
Group & Trials & Historical (\%) & Current (\%) & $\Delta$ (pp) \\
\midrule
Atomic seen & 540 & 90.37 & \textbf{96.11} & +5.74 \\
Composite seen & 480 & 83.96 & \textbf{93.33} & +9.38 \\
Composite unseen & 480 & 63.96 & \textbf{81.04} & +17.08 \\
Overall & 1500 & 79.87 & \textbf{90.40} & +10.53 \\
\bottomrule
\end{tabular}
\end{table}

The current system obtains \textbf{1,356/1,500 successes (90.40\%)}:
519/540 on atomic-seen tasks, 448/480 on composite-seen tasks, and 389/480
on composite-unseen tasks. Unseen tasks receive no task-specific skill notes.
Compared with the historical Astra deployment using the same skill
allocation, success increases by 10.53 percentage points overall and by
17.08 points on composite-unseen tasks. The earlier manuscript's 85.60\%
aggregate instead enabled skills on all 50 tasks. It remains a separate
historical result, not the matched-skill baseline in
Table~\ref{tab:astra63results}. These are author-run results; the present
analysis does not establish an official leaderboard placement.

\begin{table}[t]
\centering\small
\caption{Cross-version subset with identical task instruction, split, layout/style and initial qpos/qvel bytes. Remaining code and budget differences prevent a model-only causal interpretation.}
\label{tab:astra63pairs}
\begin{tabular}{lrrrr}
\toprule
Group & Pairs & Historical & Current & $\Delta$ (pp) \\
\midrule
Atomic seen & 507 & 457/507 & 486/507 & +5.72 \\
Composite seen & 402 & 335/402 & 374/402 & +9.70 \\
Composite unseen & 458 & 292/458 & 370/458 & +17.03 \\
Overall & 1367 & 1084/1367 & 1230/1367 & +10.68 \\
\bottomrule
\end{tabular}
\end{table}

On the 1,367 pairs with identical recorded initial states and scene metadata,
success rises from 1,084/1,367 (79.30\%) to 1,230/1,367 (89.98\%). There are
203 historical-failure/current-success pairs and 57 transitions in the
opposite direction. This sensitivity check preserves the direction of the
aggregate improvement, but it does not control the model, visual-measurement
implementation, context handling or reply budget. In particular, 41 current
atomic successes take more than 40 replies. Their outcomes do not provide
a counterfactual evaluation under the historical 40-reply limit.

\subsection{Control Participation and Computational Cost}
\begin{table}[t]
\centering\small
\caption{Current mean executed steps by tool family. The VLA interface includes its internal Monitor-controlled and gripper-completion actions; its steps are not all raw neural-policy actions. All 1,500 episode step totals reconcile with the call logs.}
\label{tab:astra63controls}
\begin{tabular}{lrrrr}
\toprule
Group & Geometry & VLA interface & Wait & G--V--G episodes \\
\midrule
Atomic seen & 226.26 & 84.08 & 0.98 & 337/540 \\
Composite seen & 1035.74 & 244.12 & 15.31 & 480/480 \\
Composite unseen & 1125.84 & 291.98 & 5.55 & 476/480 \\
Overall & 773.16 & 201.82 & 7.03 & 1293/1500 \\
\bottomrule
\end{tabular}
\end{table}

Executed tool-step increments reconcile with the saved episode totals for
all 1,500 episodes. Geometry contributes 773.16 steps per episode, the VLA
interface 201.82, and explicit waiting 7.03. Relative to the same-skill
historical aggregate, these replace 799.15, 315.62 and 7.67 steps,
respectively. Thus most of the reduction in executed steps is associated
with the VLA interface. That interface includes visual review and gripper
completion, so this observation cannot isolate neural-policy efficiency.

Considering positive-step geometry/VLA calls and collapsing adjacent actions
from the same family, 1,293 of
1,500 trajectories contain a geometry--VLA--geometry sequence, including
480/480 composite-seen and 476/480 composite-unseen episodes. These
sequences document the implemented cooperation pattern. They do not
assign causal credit for successful outcomes to either executor.

\begin{table}[t]
\centering\small
\caption{Mean cost per retained episode, including failures, under the same skill allocation as Table~\ref{tab:astra63results}. Time includes environment and service waits; replaced attempts are not recovered.}
\label{tab:astra63cost}
\begin{tabular}{lrrr}
\toprule
Metric & Historical & Current & Change (\%) \\
\midrule
Control steps & 1122.44 & 982.00 & -12.5 \\
Episode time (s) & 425.70 & 653.05 & +53.4 \\
Planner turns & 33.09 & 48.54 & +46.7 \\
Planner input (M) & 1.04 & 1.99 & +92.3 \\
Planner output (k) & 5.71 & 7.46 & +30.5 \\
VLA calls & 3.78 & 4.35 & +15.1 \\
Monitor events & 4.39 & 3.75 & -14.5 \\
\bottomrule
\end{tabular}
\end{table}

Higher retained success and fewer control steps do not imply lower total
computational cost. Mean episode time rises from 425.70 to 653.05 seconds
(53.4\%), and mean planner input from 1.035M to 1.991M tokens (92.3\%).
Mean planner turns increase from 33.09 to 48.54 and VLA calls from 3.78
to 4.35, despite the reduction in VLA-interface steps. Episode time includes
environment execution and service waits across different deployments;
it is not a matched measurement of model inference latency.

The 5,632 saved Monitor events all contain usage records and
report \tool{ok=true}. There are 396 episodes with no Monitor event, which is compatible
with trajectories that do not invoke its contact-stage checks. Mean Monitor
input/output usage is 8,175/712 tokens per retained episode, separately
from planner usage; mean recorded Monitor latency is 29.37 seconds.
These retained records exclude unrecovered overwritten attempts and do
not reconstruct a complete service bill or establish failure-free service.

\subsection{Remaining Failures and Historical Evidence}
Of 144 failed episodes, 91 are composite-unseen. Four unseen tasks account
for 51/91 of those failures: HeatKebabSandwich (13/30 successes),
CuttingToolSelection (17/30), MakeIceLemonade (18/30), and WeighIngredients
(21/30). All 17 HeatKebabSandwich failures end at replies 99--100, making
long-horizon completion a useful diagnostic focus. By contrast, the 13
CuttingToolSelection failures end with \tool{finish} at replies 32--90,
and all nine WeighIngredients failures end at replies 47--76. Across all
tasks, failure termination labels are 117 \tool{finish}, 11
\tool{episode\_over}, and 16 \tool{turn\_limit}. A \tool{finish} label
does not itself mean that the planner asserted success; it also permits
giving up. Textual traces alone do not establish the physical failure cause.

Large task-level gains include SeparateFreezerRack (6/30 to 22/30),
PanTransfer (14/30 to 29/30), GatherTableware (8/30 to 23/30), and
HeatKebabSandwich (1/30 to 13/30). Regressions include CuttingToolSelection
(24/30 to 17/30), ScrubCuttingBoard (29/30 to 24/30), and MakeIceLemonade
(22/30 to 18/30). Appendix~\ref{app:astra63} supplies all 50 task counts
and failed seeds. With only 30 trials per task, these differences should
not be interpreted as isolated, stable effects of a particular mechanism.

The earlier all-task skills comparison remains 992/1,500 without notes
versus 1,284/1,500 with adapted notes. Its executor, Monitor-stage and token
analyses are preserved in Appendix~\ref{app:historicalresults}, with the
historical full-task tables in Appendix~\ref{app:rc50full}. They support
claims about that deployment's skill package; no new within-Astra-6.3
skills or component ablation was run.

\section{Scope and Limitations}
The evidence supports a working execution harness and a system-level update.
It does not independently isolate the VLA, Monitor, memory, staged handoff,
or planner-model contribution. The historical skills studies supply notes
for composite-unseen tasks; the current evaluation disables those notes.
The current 90.40\% retained rate therefore has a different skill allocation
from the historical 85.60\% all-task-skills result. Cross-version gains
also change the observation interface and atomic reply budget, and 133
task/seed slots do not have byte-identical initial states.

Error-triggered replacements and incomplete preservation of old attempts
prevent a full first-attempt or billing reconstruction. The recorded API
model names do not establish immutable serving revisions. Current evidence
is from author-run, locally seeded pretrain scenes and does not establish
an official leaderboard placement. Local physical outcomes lack independent
labels; a positive Monitor judgment or a finished tool call is not proof of
task completion. Text-log failure descriptions require video review before
assigning detailed physical causes.

The new system reduces executed steps but increases retained episode time
and planner tokens. VLA-interface steps include internal completion control,
and historical VLA-path wall time includes visual review and service waits.
Neither measure attributes success exclusively to one executor. The stereo front end assumes known calibration, robot geometry and a floor
frame. Repeated textures can produce mutually consistent wrong matches;
transparent or weakly textured surfaces can remain unmeasured. No independent
depth-accuracy study is provided. Dialogue compaction is implemented but
unused in these retained episodes. The study concerns simulation and does
not establish real-robot transfer.

\section{Conclusion}
We introduce an observation-guided execution harness on top of HexaShell's
code-writing planner and geometric foundation. VLA executes selected local
contact stages; a stateful runtime checks capture and extraction, gates
release, completes opening, and coordinates return to geometric motion or
planner review. The updated \tool{gpt-6.3-astra} deployment obtains
\textbf{1,356/1,500 retained successes (90.40\%)} with task skills enabled
only for seen tasks, including \textbf{81.04\%} on composite-unseen tasks
without task-specific notes. Relative to the historical system with the
same skill allocation, success improves by 10.53 points and mean executed
steps decrease by 12.5\%, with higher elapsed time and planner-token usage.
The updated evaluation and separately labeled historical studies describe
both the cooperation of learned local manipulation with explicit spatial
control and the compute tradeoffs of the resulting system.

\bibliographystyle{plainnat}
\begingroup
\raggedright\small
\bibliography{references}
\endgroup
\clearpage
\onecolumn
\appendix
\section{Workflow Implementation Details}
\label{app:workflow}
This appendix records the shared local-handoff operational defaults and a
compact rendering of the local control logic. These values describe the audited
run, not a tuned optimum or constants portable to another robot.
The workflow and native comparison are in Sections~\ref{sec:workflow}
and \ref{sec:comparison}.

\begin{table}[H]
\centering\small
\caption{Audited local-execution defaults. All applied actions remain inside
the native episode control-step horizon.}
\label{tab:workflowdefaults}
\begin{tabularx}{\linewidth}{@{}P{.29\linewidth}X@{}}
\toprule
Setting & Value and interpretation \\
\midrule
VLA observation & Three RGB views at $256\times256$ and robot state;
the position-memory table is not passed to the policy. \\
Local step cap & 320 by default, further bounded by remaining episode steps. \\
Closure stability & Completed close command, at least three closing steps,
and three stable-width steps; successive width changes at most 0.5\,mm. \\
Closure wait & At most 32 control steps. \\
Extraction condition & End-effector displacement at least 5\,cm, sustained for
five control steps, relative to closure-candidate onset; not object height. \\
Extraction wait & 64 control steps; a timeout requests review without waiving
the displacement or visual-evidence requirements. \\
Uncertainty handling & At most one eight-step VLA observation window, and
at most three grasp judgments per local attempt/continuation. Reopening does
not reset that review budget. \\
Opening completion & Opening-only actions; zero arm/base/torso increments.
For this Panda configuration: fully open command, measured gap at least
7.5\,cm, and three width-stable steps. \\
Opening wait & At most 32 control steps; timeout requests planner review. \\
Memory summary & Up to 12 relevant records within 4,200 characters. Only the
latest automatic summary enters subsequent requests; full traces remain saved. \\
\bottomrule
\end{tabularx}
\end{table}

\subsection{Local Pick and Place Logic}
The pseudocode below is an explanatory abstraction of responsibilities across
the VLA adapter and host. It omits RPC transport and logging details. Helper
names are not added public primitives. A grasp result returns normally;
review and release exceptions end the cell. Rechecks remain bounded and do not
convert invalid API responses into physical labels.

\begin{lstlisting}[language=Python,caption={Local handoff logic. The planner still decides whether and when to call the tool.}]
def reviewed_pick(local_goal, budget):
    run_vla_until_settled_closure(budget)
    candidate = review_rgb("closed", local_goal)
    candidate = bounded_pick_recheck_if_uncertain(candidate)
    if not valid_positive_capture(candidate):
        interrupt_cell("monitor_review")

    # VLA retains control during extraction.
    run_vla_until_displacement_or_timeout(budget)
    extracted = review_rgb("extraction", local_goal)
    extracted = bounded_pick_recheck_if_uncertain(extracted)
    if not (sustained_end_effector_displacement()
            and valid_target_comotion_clearance(extracted)):
        interrupt_cell("monitor_review")
    synchronize_geometry_to_measured_state()
    mark_old_positions_for_review()
    return "grasp_review"  # normal tool return

def proposed_place_open(local_goal, pending_action, budget):
    permission = review_rgb("pre_release", local_goal)
    if not valid_positive_permission(permission):
        discard_pending_action_and_cached_chunk()
        interrupt_cell("monitor_review")

    # Replace the proposed VLA action with explicit control.
    opened = complete_opening_with_zero_motion(budget)
    synchronize_geometry_to_measured_state()
    mark_old_positions_for_review()
    interrupt_cell("release_review" if opened
                   else "monitor_review")
\end{lstlisting}

Reopening during pick invalidates the old capture candidate and requires a new
closure check within the existing review budget. Articulation operations
\tool{arc/push\_arc} skip these grasp/place checks; \tool{rim\_pick} enters pick
handling only for explicit pick/grasp/lift instructions. Caps, environment
termination, and service errors can end execution before a schematic sequence
finishes. As described in Section~\ref{sec:information}, terminal task success
ends host execution before a tool return or another planner request; it is not
a local grasp or release judgment. The current public VLA return omits the
success/ok attributes. In the historical balanced 39-trial trace audit,
all 6,761 normally returned VLA calls reported \tool{success=False}; terminal
stops were recorded separately. That older interface check is retained as
historical evidence, not as a field still exposed by the current tool or
an independent certification of every observation channel.

\subsection{Inputs, Outputs, and Traceability}
A cell receives the live tool interface and persistent execution context.
Its record contains generated code, tool arguments, observation references,
executed-step intervals, returned values or interruption reasons, and budget
use. A planner turn additionally records the actual system and task messages,
included memory and skills, submitted images, returned text and code, execution
feedback, and subsequent response. Only reasoning text returned by the service
is observable; hidden internal reasoning is not assumed recoverable.

Each Monitor check records \tool{event.json} and its input images below
\path{episode/monitor/session/event/}. The event includes checkpoint, local
instruction, prompt, structured verdict, raw reply, usage when available,
latency, and request attempts. Per-step actions distinguish VLA predictions from
explicit gripper completion and applied from vetoed actions. A positive Monitor
response is a prediction about a local stage, not an independently established
success label.

\subsection{Current Observation and Context Implementation}
\label{app:implementationupdate}
The audited source update changes the observation front end, planner history
handling and success-feedback interface. The local VLA adapter, Monitor gate
and structured-memory implementation are unchanged relative to the previous
paper's code reference. That reference is not asserted to be the exact
working-tree snapshot of every historical run. Table~\ref{tab:implementationdefaults}
records current settings, and Table~\ref{tab:runtimev20} reports their observed
use in the retained cohort.

\begin{table}[H]
\centering\small
\caption{Current implementation defaults from the evaluated source. Stereo
thresholds are engineering choices, not calibrated confidence guarantees;
context and image limits are runtime settings.}
\label{tab:implementationdefaults}
\begin{tabularx}{\linewidth}{@{}P{.29\linewidth}X@{}}
\toprule
Component & Rule \\
\midrule
Stereo matching & Calibrated left/right RGB at $512\times512$; bidirectional
SGBM with a 5-pixel block and a nominal 0.5--4.0\,m rectified-depth range. \\
Cross-view consistency & Reprojected optical-axis depths must agree within
$0.005\,\mathrm{m}+0.02z$, where $z$ is depth in the other camera. \\
Floor rejection & Remove matched points more than 5\,cm below the known
floor plane ($z=0$ in the initial base frame). \\
Wrist projection & Retain stereo points whose source/wrist RGB channels
differ by at most 30 on the 0--255 scale; use nearest-point projection and
local depth filtering to limit background leakage. \\
Robot occlusion & Project robot parts from its own joints. A wrist point
can override the mask when it lies more than $0.03\,\mathrm{m}+0.05z_r$
in front of the nearest projected robot depth $z_r$. \\
Image window & Upper threshold 30 entries or 10,000,000 image-URI bytes;
trim oldest unpinned images toward 20 entries and 70\% of that byte budget.
Task-card start images stay pinned. \\
Context trigger & Configured budget 262,144 tokens; trigger at 235,929
estimated tokens, also leaving reply and summary headroom. \\
Summary fallback & At most six requests when context rejection requires
shorter input; otherwise retain newest reply/tool-result groups toward a
64,000-token estimate, always preserving the newest group. \\
\bottomrule
\end{tabularx}
\end{table}

\paragraph{Partial geometry and uncertainty.}
A wrist depth value is transferred stereo evidence, not an independent depth
sensor reading. Point-cloud fusion and outline fitting retain warnings about
partial coverage and background surfaces. If no supported depth is available,
\tool{to\_world} returns an unavailable position or accepts an explicit
same-point correspondence or plane height. Triangulation reports ray gap and
viewing-angle warnings; a plane projection depends on the supplied height.
Repeated textures can still satisfy the consistency test with an incorrect
match, and color/occlusion filtering is heuristic. These checks do not establish
independently measured depth accuracy.

\paragraph{Compaction without resetting execution.}
The runtime estimates the next request from the latest gateway usage and
estimated additions: one token per four UTF-8 text bytes and 1,844 tokens per
image. It can request a summary at its threshold or after a context-length
rejection. The system prompt, task card and start views remain; the summary
replaces the remaining dialogue, while the Python session, host memory and
physical state persist. Subsequent observation is needed for fresh images.
If a summary request is still too large, oldest reply groups are removed
before retrying. Failure to obtain a summary falls back to recent groups and
an explicit history-loss notice when older groups can be removed. Summary
usage, if any, enters planner token totals without counting as an ordinary
planner turn. Neither summary requests nor fallback compaction occurred in
this cohort.

\begin{table}[H]
\centering\small
\caption{Observed history management in the current 1,500-episode cohort. Image removal counts refer to request-history entries, not deletion of archived images. No dialogue-summary or fallback compaction occurred.}
\label{tab:runtimev20}
\begin{tabular}{lrrrr}
\toprule
Group & Episodes & Image-trimmed & Images removed & Compactions \\
\midrule
Atomic seen & 540 & 157 & 3,074 & 0 \\
Composite seen & 480 & 454 & 18,635 & 0 \\
Composite unseen & 480 & 463 & 21,591 & 0 \\
Overall & 1500 & 1074 & 43,300 & 0 \\
\bottomrule
\end{tabular}
\end{table}

Image trimming changes only the request history: it leaves placeholders and
preserves the separate recorded trace. It is active in 157 atomic-seen,
454 composite-seen and 463 composite-unseen episodes. The zero compaction
count is verified from both final counters and the complete event logs, so
no empirical context-compression benefit is claimed for this evaluation.

\FloatBarrier
\section{Astra 6.3 Cohort: Provenance and Full Task Results}
\label{app:astra63}
This appendix concerns only the updated cohort audited on December 29,
2026. The historical studies follow in separate appendices.

\subsection{Coverage, Configuration and Retention}
The final plan, result summaries and process-status records agree on
18 atomic-seen, 16 composite-seen and 16 composite-unseen tasks. Every task
has exactly seeds 20--49: 540, 480 and 480 retained episodes, respectively.
There are no missing, duplicate or extra task/seed pairs. All recordings
are complete, all processes exit with code zero, and all initial-state
trajectory rows are at step zero. The batch directory's original ten-seed
name is not used to infer coverage.

All 1,500 planner records name \tool{gpt-6.3-astra} in both configured
and sent-model fields, with xhigh reasoning, an 8,192-token reply ceiling,
the Responses API and a 7,200-second episode budget. Atomic/composite
reply limits are 60/100. Task skills are enabled in all 1,020 seen episodes
and disabled in all 480 unseen episodes; settings, task cards, planned
conditions and actual task-note prompt sections agree. The latter check
concerns saved prompts, not an exhaustive certification of every external
dependency. The RGB stereo observation path and omission of intermediate
task-success attributes are described in Section~\ref{sec:evaluation}.

Combining planned source records with installed error-resume records
assigns 1,000 episodes to source commit \tool{80221b5} and 500 to
\tool{bea9af2}. Between these commits, the recorded diff removes the
16 unseen skill files and changes one ignore rule; the runtime is unchanged.
The source snapshots for the seven linked resume jobs have empty working-tree
patches. The stored Monitor gate has the same hash across the reviewed
snapshots. We do not infer an immutable served-model revision from its alias.

Seven linked jobs contain 49 resume attempts and 43 distinct installed
episode replacements. Every selected reason is recorded as \tool{error};
37 replacement outcomes succeed and six fail. The last root progress file
describes only the final replacement and is not a complete retry history.
Sixteen result hashes differ from the merge manifest and 23 outcomes differ
from a merge-time summary; all such differences are linked to installed
replacements. These two counts need not be disjoint. No unexplained
manifest/summary changes remain in the audit.

The retained outcomes therefore support a success estimate under the
recorded error-replacement procedure. They do not support an estimate of
strict first-attempt reliability. Some source directories and overwritten
attempts are no longer present, preventing recovery of every earlier
trajectory and its token or time cost. The selected evidence archive
contains 108,390 files (4,365,742,797 bytes): result/configuration/prompt
records, tool and event logs, executed cells, Monitor text, and all 1,500
compressed state trajectories. Its path/size inventory is complete, and
all 4,510 key result/prompt/trajectory/metadata files match the source hashes.
Frame arrays, images and videos remain outside this copied evidence set;
this analysis does not claim a new video-based physical failure annotation.

\subsection{Cross-Version Comparability and Accounting}
The historical comparison selects skills-enabled episodes for seen tasks
and skills-disabled episodes for unseen tasks. Matching instruction,
split, layout/style and initial qpos/qvel byte hashes retains 507 atomic,
402 composite-seen and 458 composite-unseen pairs, totaling 1,367.
Across all 1,500 labeled pairs, 24 layout identifiers, 24 style identifiers
and 12 instructions differ; these sets overlap. All task horizons match.
The strict subset still changes the model, observation implementation,
context handling, seen-task skills and atomic reply limit. It is not a
controlled model-only comparison.

Every episode's public-call step increments sum to its final executed
step count, and counted VLA calls match the result summary. Geometry
includes \tool{goto}, \tool{drive}, \tool{gripper}, \tool{home},
\tool{arc}, \tool{push\_arc} and \tool{rim\_pick}; \tool{run\_vla}
is the VLA interface, and \tool{wait} is separate. Observation and
measurement queries, including \tool{things}, can consume no control steps.
The latter exposes the visually measured object catalog, not simulator
object ground truth. A geometry--VLA--geometry occurrence is a contiguous
three-family subsequence after retaining positive-step geometry/VLA calls
and collapsing repeated families; observation and wait calls are excluded. Participation and interface steps are not causal
attributions of success.

All cost means include retained failures. Cached input is a subset of
reported planner input and is not added twice; reasoning usage is not
added again to output. Mean planner cached input is 612,192 tokens and
mean reasoning usage is 2,940 tokens. Monitor input, output and latency
are measured separately. Different machines, service waits and unrecovered
attempts limit latency and monetary comparisons. The new evidence does
not update the historical executor wall-time shares or Monitor-stage
classification rates in the following appendix.

\subsection{Task-Level Counts}
The next three tables report current success counts and every failed seed.
Historical counts use the same seen/unseen skill switches, but the earlier
system protocol. Test-task failures identify limitations of the frozen
evaluation; they are not used here to construct unseen-task-specific notes.
\begingroup\small
\setlength{\tabcolsep}{3pt}
\begin{longtable}{@{}P{.35\linewidth}rrrP{.31\linewidth}@{}}
\caption{Current Atomic seen task results, 30 trials each. Historical counts use the same skill switch but the previous system protocol. Failed seeds refer to the current retained run.}\label{tab:astra63tasksatomicseen}\\
\toprule Task & Hist. & Current & Rate (\%) & Failed seeds \\ \midrule
\endfirsthead
\toprule Task & Hist. & Current & Rate (\%) & Failed seeds \\ \midrule
\endhead
\midrule\multicolumn{5}{r}{Continued on next page}\\\endfoot
\bottomrule\endlastfoot
\texttt{CloseBlenderLid} & 15 & 22 & 73.33 & 23, 24, 25, 27, 28, 41, 45, 49 \\
\texttt{CloseFridge} & 29 & 30 & 100.00 & -- \\
\texttt{CloseToasterOvenDoor} & 29 & 28 & 93.33 & 30, 44 \\
\texttt{CoffeeSetupMug} & 19 & 30 & 100.00 & -- \\
\texttt{NavigateKitchen} & 30 & 30 & 100.00 & -- \\
\texttt{OpenCabinet} & 27 & 28 & 93.33 & 26, 31 \\
\texttt{OpenDrawer} & 29 & 30 & 100.00 & -- \\
\texttt{OpenStandMixerHead} & 27 & 25 & 83.33 & 27, 30, 36, 46, 49 \\
\texttt{PickPlaceCounterToCabinet} & 25 & 28 & 93.33 & 23, 49 \\
\texttt{PickPlaceCounterToStove} & 27 & 30 & 100.00 & -- \\
\texttt{PickPlaceDrawerToCounter} & 30 & 30 & 100.00 & -- \\
\texttt{PickPlaceSinkToCounter} & 28 & 30 & 100.00 & -- \\
\texttt{PickPlaceToasterToCounter} & 29 & 30 & 100.00 & -- \\
\texttt{SlideDishwasherRack} & 30 & 29 & 96.67 & 20 \\
\texttt{TurnOffStove} & 28 & 30 & 100.00 & -- \\
\texttt{TurnOnElectricKettle} & 29 & 29 & 96.67 & 44 \\
\texttt{TurnOnMicrowave} & 30 & 30 & 100.00 & -- \\
\texttt{TurnOnSinkFaucet} & 27 & 30 & 100.00 & -- \\
\end{longtable}
\endgroup

\begingroup\small
\setlength{\tabcolsep}{3pt}
\begin{longtable}{@{}P{.35\linewidth}rrrP{.31\linewidth}@{}}
\caption{Current Composite seen task results, 30 trials each. Historical counts use the same skill switch but the previous system protocol. Failed seeds refer to the current retained run.}\label{tab:astra63taskscompositeseen}\\
\toprule Task & Hist. & Current & Rate (\%) & Failed seeds \\ \midrule
\endfirsthead
\toprule Task & Hist. & Current & Rate (\%) & Failed seeds \\ \midrule
\endhead
\midrule\multicolumn{5}{r}{Continued on next page}\\\endfoot
\bottomrule\endlastfoot
\texttt{DeliverStraw} & 26 & 30 & 100.00 & -- \\
\texttt{GetToastedBread} & 26 & 28 & 93.33 & 37, 43 \\
\texttt{KettleBoiling} & 28 & 30 & 100.00 & -- \\
\texttt{LoadDishwasher} & 26 & 30 & 100.00 & -- \\
\texttt{PackIdenticalLunches} & 17 & 23 & 76.67 & 20, 22, 26, 29, 34, 37, 41 \\
\texttt{PreSoakPan} & 29 & 30 & 100.00 & -- \\
\texttt{PrepareCoffee} & 24 & 26 & 86.67 & 23, 27, 31, 40 \\
\texttt{RinseSinkBasin} & 27 & 29 & 96.67 & 31 \\
\texttt{ScrubCuttingBoard} & 29 & 24 & 80.00 & 28, 30, 31, 32, 38, 41 \\
\texttt{SearingMeat} & 27 & 29 & 96.67 & 44 \\
\texttt{SetUpCuttingStation} & 26 & 27 & 90.00 & 35, 38, 42 \\
\texttt{StackBowlsCabinet} & 28 & 29 & 96.67 & 48 \\
\texttt{SteamInMicrowave} & 19 & 27 & 90.00 & 21, 31, 41 \\
\texttt{StirVegetables} & 24 & 27 & 90.00 & 28, 29, 44 \\
\texttt{StoreLeftoversInBowl} & 24 & 29 & 96.67 & 36 \\
\texttt{WashLettuce} & 23 & 30 & 100.00 & -- \\
\end{longtable}
\endgroup

\begingroup\small
\setlength{\tabcolsep}{3pt}
\begin{longtable}{@{}P{.35\linewidth}rrrP{.31\linewidth}@{}}
\caption{Current Composite unseen task results, 30 trials each. Historical counts use the same skill switch but the previous system protocol. Failed seeds refer to the current retained run.}\label{tab:astra63taskscompositeunseen}\\
\toprule Task & Hist. & Current & Rate (\%) & Failed seeds \\ \midrule
\endfirsthead
\toprule Task & Hist. & Current & Rate (\%) & Failed seeds \\ \midrule
\endhead
\midrule\multicolumn{5}{r}{Continued on next page}\\\endfoot
\bottomrule\endlastfoot
\texttt{ArrangeBreadBasket} & 23 & 28 & 93.33 & 32, 45 \\
\texttt{ArrangeTea} & 18 & 23 & 76.67 & 23, 25, 28, 37, 39, 47, 49 \\
\texttt{BreadSelection} & 22 & 27 & 90.00 & 31, 47, 49 \\
\texttt{CategorizeCondiments} & 23 & 28 & 93.33 & 32, 45 \\
\texttt{CuttingToolSelection} & 24 & 17 & 56.67 & 20, 22, 25, 27, 30, 32, 33, 38, 39, 43, 44, 45, 46 \\
\texttt{GarnishPancake} & 22 & 29 & 96.67 & 22 \\
\texttt{GatherTableware} & 8 & 23 & 76.67 & 20, 28, 32, 34, 35, 40, 41 \\
\texttt{HeatKebabSandwich} & 1 & 13 & 43.33 & 21, 23, 24, 26, 28, 30, 32, 33, 34, 35, 36, 37, 38, 40, 41, 47, 49 \\
\texttt{MakeIceLemonade} & 22 & 18 & 60.00 & 20, 22, 26, 27, 31, 32, 34, 37, 38, 39, 40, 45 \\
\texttt{PanTransfer} & 14 & 29 & 96.67 & 41 \\
\texttt{PortionHotDogs} & 23 & 29 & 96.67 & 25 \\
\texttt{RecycleBottlesByType} & 30 & 29 & 96.67 & 42 \\
\texttt{SeparateFreezerRack} & 6 & 22 & 73.33 & 21, 23, 26, 27, 36, 38, 46, 49 \\
\texttt{WaffleReheat} & 28 & 28 & 93.33 & 39, 48 \\
\texttt{WashFruitColander} & 23 & 25 & 83.33 & 20, 26, 34, 40, 48 \\
\texttt{WeighIngredients} & 20 & 21 & 70.00 & 20, 24, 25, 34, 35, 36, 39, 48, 49 \\
\end{longtable}
\endgroup

\FloatBarrier

\section{Historical Astra Skills and Executor Studies}
\label{app:historicalresults}
All results in this appendix use the earlier deployment and its original
conditions, not the current Astra 6.3 cohort. K0 disables task notes; K2
enables them for all 50 tasks, including composite-unseen. The RGB-D
measurement path and 40/100 reply budgets belong to that historical protocol.
The following published-score context is explicitly a December 2 snapshot.

\subsection{Task Performance}
\begin{table*}[t]
\centering\small
\begin{adjustbox}{max width=\linewidth}
\begin{tabular}{@{}llrrrr@{}}
\toprule
Trials/task & Task knowledge & Atomic seen & Comp. seen & Comp. unseen & Overall \\
\midrule
30 & No skills & 74.81 & 58.54 & 63.96 & 992/1,500 (66.13) \\
30 & Adapted skills & 90.37 & 83.96 & 81.88 & 1,284/1,500 (85.60) \\
39 & No skills & 75.50 & 58.97 & 64.10 & 1,298/1,950 (66.56) \\
39 & Adapted skills & 91.60 & 83.81 & 81.73 & 1,676/1,950 (85.95) \\
\bottomrule
\end{tabular}
\end{adjustbox}
\caption{Historical Astra protocol: Balanced Monitor results. Group columns show success rates (percent); overall shows successes/trials (percent). The 39-trial extension includes the designated 30-trial cohort; rows are not independent replications.}
\label{tab:coverage}
\end{table*}

With adapted skills, the historical Monitor cohort obtains \textbf{1,284/1,500
successes (85.60\%)} versus \textbf{992/1,500 (66.13\%)} without task notes,
a difference of \textbf{19.47 percentage points}. Gains occur in all three
task groups and are largest on composite-seen tasks. Across 50 tasks,
40 improve, four tie, and six regress. Examples include ScrubCuttingBoard
(3/30 to 29/30), GatherTableware (8/30 to 27/30), and OpenDrawer
(11/30 to 29/30); CloseBlenderLid falls from 21/30 to 15/30.

The 39-trial extension gives \textbf{1,676/1,950 (85.95\%)} with skills
and \textbf{1,298/1,950 (66.56\%)} without, a difference of
\textbf{19.38 points}. This extension contains the original 30-trial records,
so the two rows are overlapping coverage checks, not independent replications.
All 50 task results for both coverages are in Appendix~\ref{app:rc50full}.

\paragraph{Leaderboard context.}
\begin{table*}[t]
\centering\small
\begin{adjustbox}{max width=\linewidth}
\begin{tabular}{@{}llrrrr@{}}
\toprule
System & Task skills & Atomic & Comp. seen & Comp. unseen & Overall \\
\midrule
Xiaomi-Robotics-1 (leaderboard) & -- & 80.2 & 57.1 & 32.1 & 57.4 \\
HexaShell (paper) & None & 65.6 & 50.6 & 61.0 & 59.3 \\
Monitor hybrid (ours) & None & 74.81 & 58.54 & 63.96 & 66.13 \\
HexaShell (paper / leaderboard) & Original & 91.1 & 85.0 & 80.0 & 85.6 \\
Monitor hybrid (ours) & Adapted & 90.37 & 83.96 & 81.88 & 85.60 \\
\bottomrule
\end{tabular}
\end{adjustbox}
\caption{Historical Astra protocol: External score context (success, percent). HexaShell values are from its paper, Table 4, and the December 2 leaderboard snapshot; Xiaomi values are from that snapshot. Our rows use 30 retained trials per task. The 18/16/16 task-group weighting defines overall SR. Scene/reset protocols and skill packages differ, so these are reported scores rather than a matched cross-method experiment.}
\label{tab:publishedcontext}
\end{table*}

Table~\ref{tab:publishedcontext} compares our full-RC50 results with published
HexaShell results~\citep[Table 4]{gao2026hexashell} and the standalone
Xiaomi policy's leaderboard entry~\citep{xiaomisubmission20261202}.
Without task skills, our $66.13\%$ is numerically 6.8 points above the
published $59.3\%$. With skills, overall scores coincide; our atomic and
composite-seen scores are about 0.7 and 1.0 points lower, while
composite-unseen is 1.9 points higher. This is not a uniform improvement.
As of December 2, 2026, the public RoboCasa365 leaderboard lists HexaShell
first, at $85.6\%$ overall~\citep{rc365leaderboardsnapshot}.
Our designated $85.60\%$ result numerically matches that displayed score.
The listed HexaShell submission reports author-run results on fixed
\tool{pretrain50} kitchens, with 30 episodes per task, and notes that official
verification is pending~\citep{hexashellsubmission20261202}; our runs use
\tool{pretrain} scenes with a locally seeded reset. Our system has no separate
entry in this snapshot. This comparison establishes score context, not a
verified leaderboard placement or a matched-protocol superiority claim.

\begin{figure}[t]
\centering
\includegraphics[width=\linewidth]{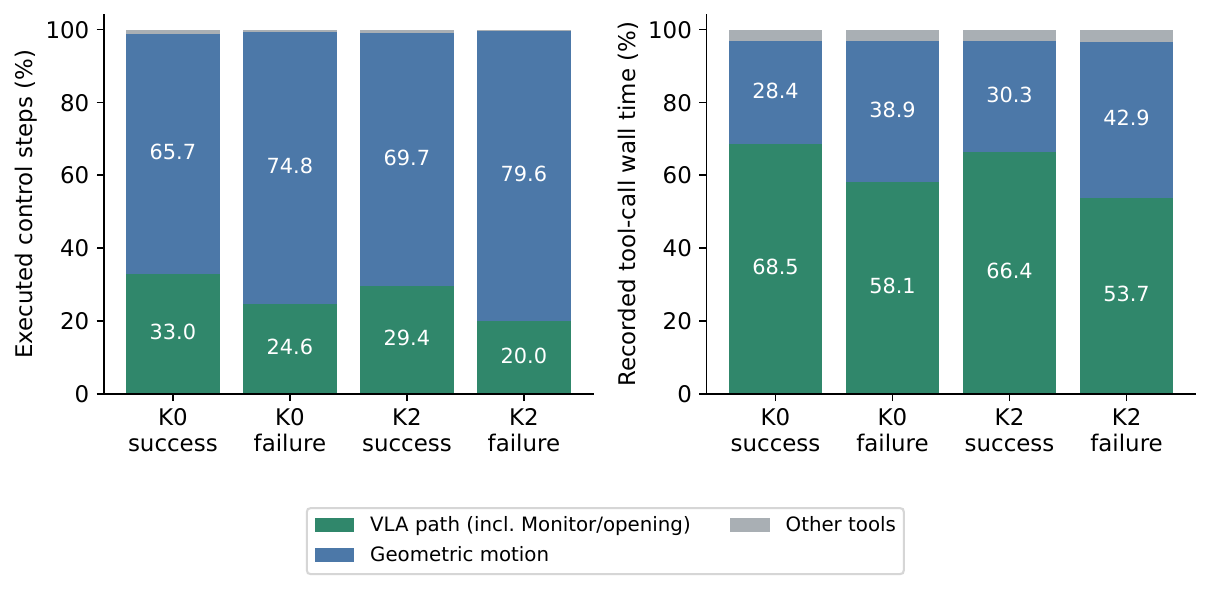}
\caption{Historical Astra 30-trial cohort, by final outcome. Left: executed control
steps. Right: recorded tool-call wall time. K0/K2 denote no task skills/adapted
skills. The VLA path includes Monitor checks and explicit opening completion.
Tool time excludes planner deliberation; it is not pure neural-policy latency.}
\label{fig:rc50results}
\end{figure}

\subsection{Full-RC50 Skills Comparisons}
\begin{table*}[t]
\centering\small
\begin{adjustbox}{max width=\linewidth}
\begin{tabular}{@{}llrrr@{}}
\toprule
Executor & Coverage & No task skills & With task skills & Diff. (pp) \\
\midrule
Contact-assisted hybrid & RC50, seeds 20--29 & 352/500 (70.40) & 440/500 (88.00) & +17.60 \\
Monitor hybrid & RC50, seeds 20--49 & 992/1,500 (66.13) & 1,284/1,500 (85.60) & +19.47 \\
\bottomrule
\end{tabular}
\end{adjustbox}
\caption{Historical Astra protocol: Full-RC50 task-skills comparisons within our hybrid. Entries are successes/trials (percent). Both use adapted notes when enabled. The historical row uses target scenes, the Monitor row pretrain scenes. Comparisons are within rows.}
\label{tab:existingskills}
\end{table*}

The historical contact-assisted hybrid improves from 352/500 to 440/500,
and the historical Monitor hybrid improves from 992/1,500 to 1,284/1,500.
For the historical hybrid, restricting to 456 matching initial-state pairs
gives 325/456 versus 399/456. Each comparison evaluates
its supplied task-knowledge package; the rows do not isolate skill rewriting
or form a controlled interaction study across executors. We use the original
paper for native HexaShell score context, rather than small local reproductions.

\subsection{Executor Roles and Participation}
\begin{table*}[t]
\centering\small
\begin{adjustbox}{max width=\linewidth}
\begin{tabular}{@{}llrrr@{}}
\toprule
Task knowledge & Executor & Calls (\%) & Steps (\%) & Tool time (\%) \\
\midrule
No skills & VLA tool path & 3.87 & 29.38 & 64.53 \\
No skills & Geometric motion & 35.74 & 69.68 & 32.68 \\
Adapted skills & VLA tool path & 3.52 & 27.58 & 63.63 \\
Adapted skills & Geometric motion & 30.70 & 71.64 & 33.10 \\
\bottomrule
\end{tabular}
\end{adjustbox}
\caption{Historical Astra protocol: Executor participation in the balanced 39-trial cohort (1,950 outcomes per condition). Each column uses its own total across all public tools. VLA-path time includes policy service, Monitor checks, and explicit opening completion; it excludes planner deliberation. Perception, state and other tools account for the remainder.}
\label{tab:executorroles}
\end{table*}

\begin{table*}[t]
\centering\small
\begin{adjustbox}{max width=\linewidth}
\begin{tabular}{@{}lrrrrrr@{}}
\toprule
Tool & K0 calls & K0 steps \% & K0 coverage \% & K2 calls & K2 steps \% & K2 coverage \% \\
\midrule
\tool{goto} & 41,633 & 41.48 & 98.1 & 30,698 & 39.11 & 98.0 \\
\tool{drive} & 8,738 & 16.72 & 80.8 & 10,028 & 22.91 & 82.9 \\
\tool{gripper} & 3,419 & 2.10 & 68.9 & 2,610 & 1.82 & 65.9 \\
\tool{home} & 1,979 & 6.39 & 63.0 & 1,498 & 6.04 & 51.1 \\
\tool{arc} & 1,040 & 1.67 & 16.2 & 488 & 0.79 & 7.4 \\
\tool{push\_arc} & 227 & 0.94 & 9.5 & 146 & 0.77 & 7.9 \\
\tool{rim\_pick} & 306 & 0.53 & 9.5 & 144 & 0.31 & 4.3 \\
\tool{run\_vla} & 6,163 & 29.23 & 97.1 & 5,205 & 27.50 & 91.7 \\
\tool{wait} & 230 & 0.95 & 9.1 & 181 & 0.75 & 7.7 \\
\tool{look} & 39,831 & 0.00 & 99.9 & 35,748 & 0.00 & 99.9 \\
\tool{measure} & 13,674 & 0.00 & 94.1 & 14,356 & 0.00 & 96.6 \\
\tool{to\_world} & 27,234 & 0.00 & 99.7 & 34,899 & 0.00 & 99.7 \\
\bottomrule
\end{tabular}
\end{adjustbox}
\caption{Historical Astra protocol: Tool participation in the full Monitor cohort. Calls include zero-step inspection and checks; step percentages use all executed control steps, and coverage is the percent of episodes with a call. The run\_vla row includes explicit opening completion, not only neural actions. Table~\ref{tab:executorroles} separates calls, steps, and tool-call time by executor.}
\label{tab:rc50tools}
\end{table*}

The 30-trial cohort contains \RCToolCalls{} public tool calls.
In successful episodes, geometry occupies 65.72\% of executed steps without
skills and 69.72\% with skills; the VLA tool occupies 32.99\% and 29.44\%.
Across all 1,500 retained episodes per condition, including failures, VLA calls
decrease from 6,163 to 5,205: 4.11 versus 3.47 calls per episode, a
$\RCVLACallReduction\%$ relative reduction, while retained task success rises.
Among 796 successful skills-enabled composite trajectories, 792 contain
an executed geometry--VLA--geometry sequence. These observations show
task-dependent cooperation rather than increasing delegation uniformly.

OpenDrawer and SlideDishwasherRack achieve 29/30 and 30/30 with skills
without VLA execution. In contrast, almost all successful composite
trajectories use both executors. Four very short RecycleBottlesByType
successes use only 1--27 geometric steps; we retain them in the denominator
but treat them as unresolved reset/scoring cases, not evidence of geometry
solving an extended manipulation. Calls and step shares measure participation,
not exclusive credit for success.

The VLA path is dominant by \emph{tool-call wall time}, not by raw call count
or control steps. In the balanced 39-trial cohort it occupies 64.53\% without
skills and 63.63\% with skills, compared with 32.68\% and 33.10\% for geometric
motion. Among successful episodes the VLA-path shares are 68.62\% and 65.96\%.
Table~\ref{tab:executorroles} reports all three denominators explicitly.
A VLA call can contain many control steps, visual checks, service waits, and
opening completion, whereas a geometric call can include a zero-step precheck.

These measurements support a workflow in which VLA handles selected local
contact operations and geometry prepares, transports, or recovers between them.
The time share includes the observation-driven handoff runtime; it cannot
be interpreted as pure VLA inference time or a causal share of task success.
The original 30-trial cohort shows the same distinction
(Figure~\ref{fig:rc50results}).

\subsection{Monitor Behavior and Execution Cost}
\begin{table*}[t]
\centering\small
\begin{adjustbox}{max width=\linewidth}
\begin{tabular}{@{}llrrrrr@{}}
\toprule
Task knowledge & Checkpoint & Checks & Positive & Negative & Uncertain & Invalid \\
\midrule
No task skills & Settled closure & 2638 & 1657 & 137 & 844 & 0 \\
No task skills & After extraction & 2097 & 927 & 42 & 1128 & 0 \\
No task skills & Before release & 1996 & 1589 & 55 & 352 & 0 \\
Adapted task skills & Settled closure & 2436 & 1583 & 109 & 744 & 0 \\
Adapted task skills & After extraction & 1971 & 913 & 45 & 1013 & 0 \\
Adapted task skills & Before release & 1804 & 1379 & 54 & 371 & 0 \\
\bottomrule
\end{tabular}
\end{adjustbox}
\caption{Historical Astra protocol: Monitor predictions by checkpoint and task knowledge. Positive, negative and uncertain are valid model judgments; invalid/API events are separate. These counts are not independently measured physical success or judge accuracy.}
\label{tab:rc50stages}
\end{table*}

The 30-trial cohort records \RCEvents{} Monitor checks. Extraction review
returns uncertainty in 1,128/2,097 checks without skills and 1,013/1,971
with skills, compared with 844/2,638 and 744/2,436 at closure.
The second review therefore receives different evidence and frequently
withholds a positive judgment; these frequencies do not establish accuracy.
All retained checks have valid structured outputs, which does not imply
failure-free service because request retries and replaced attempts are
outside that count.

\begin{table*}[t]
\centering\small
\begin{adjustbox}{max width=\linewidth}
\begin{tabular}{@{}lrr@{}}
\toprule
Metric & No task skills & Adapted task skills \\
\midrule
Control steps & 1,194.41 & 1,061.62 \\
Episode wall time (s) & 467.65 & 403.56 \\
Planner turns & 36.64 & 31.36 \\
Planner input tokens & 1,128,114.77 & 978,712.13 \\
Cached planner input (subset) & 483,456.13 & 432,609.97 \\
Planner output tokens & 6,420.80 & 5,291.77 \\
VLA tool calls & 4.11 & 3.47 \\
Monitor checks & 4.49 & 4.14 \\
Monitor latency (s, inside episode) & 44.63 & 42.19 \\
Reported Monitor input tokens & 10,573.89 & 9,738.78 \\
Reported Monitor output tokens & 1,212.97 & 1,120.63 \\
\bottomrule
\end{tabular}
\end{adjustbox}
\caption{Historical Astra protocol: Mean cost over all 1,500 retained outcomes in each condition, including failures. Monitor time is already included in episode time. Missing request usage and overwritten attempts prevent a complete billing estimate; cached tokens are not additional input tokens.}
\label{tab:rc50fullcost}
\end{table*}

With skills, mean control steps fall from 1,194.41 to 1,061.62
(a $\RCControlStepReduction\%$ relative reduction), recorded
episode time from 467.65 to 403.56 seconds, and planner input from
1.128 million to 0.979 million tokens. Monitor time is included in episode time.

\paragraph{Token use and planning rounds.}
Planner input and output decrease by 13.24\% and 17.58\%, respectively,
while mean planning turns fall from 36.64 to 31.36 (14.41\%). Input per
turn, computed as total input divided by total turns, slightly increases
from 30.8k to 31.2k. Thus the lower cumulative input accompanies fewer
interactions, rather than shorter average requests.
Table~\ref{tab:tokenstrata} separates task groups and final outcomes.
Mean input falls by 16.07\%, 14.69\%, and 11.12\% on atomic-seen,
composite-seen, and composite-unseen tasks. However, successful-episode
means rise from 0.852M to 0.872M, while failed-episode means fall from
1.668M to 1.611M. The overall reduction therefore also reflects fewer
expensive failures; it is not a uniform saving within successful trajectories.
Outcome-conditioned groups contain different episodes and do not identify
the causal contribution of any single mechanism.

\paragraph{Caching and Monitor overhead.}
Cached input is already included in planner input. Its token-weighted
fraction is 42.86\% without skills and 44.20\% with skills; uncached input
falls from 644.7k to 546.1k (15.29\%). Adding reported Monitor usage gives
1.146M versus 0.995M total input-plus-output tokens per episode, a 13.21\%
reduction. Monitor accounts for 1.03\% and 1.09\% of these token totals,
respectively. Token share is not a monetary or latency share: input,
cached input, and output may have different prices, and VLA compute is
outside this language-model accounting. Missing retry usage and overwritten
attempts prevent reconstruction of the complete bill.

\paragraph{Comparison with native costs.}
HexaShell's detailed input/output/cache table reports RoboDojo costs, not
RoboCasa365~\citep[Appendix I.5]{gao2026hexashell}. Its RoboCasa comparison
reports reasoning tokens and time for two reasoning-effort settings, without
a complete input/output/cache breakdown. We therefore do not claim lower
total token cost than native HexaShell or substitute small local reproductions
for that missing comparison. Our cost evidence concerns the full-RC50
skills comparison within the hybrid.
Extended-cohort process and cost totals are provided in
Appendix~\ref{app:coverage}, with token accounting in Appendix~\ref{app:tokencost}.

\subsection{Sensitivity to Initial State and Retention}
\begin{table*}[!t]
\centering\small
\begin{adjustbox}{max width=\linewidth}
\begin{tabular}{@{}lrrrr@{}}
\toprule
Selection & Pairs & K0 successes & K2 successes & Difference (pp) \\
\midrule
All retained task/seed slots & 1500 & 992/1500 & 1284/1500 & +19.47 \\
Matching scene, instruction, qpos/qvel & 1378 & 928/1378 & 1172/1378 & +17.71 \\
No error-resume plan in either condition & 1140 & 749/1140 & 975/1140 & +19.82 \\
Both criteria & 1049 & 701/1049 & 891/1049 & +18.11 \\
\bottomrule
\end{tabular}
\end{adjustbox}
\caption{Historical Astra protocol: Full-cohort and sensitivity comparisons. Matching requires actual initial-state hashes and task metadata, not seed identity alone. No-resume subsets exclude either-condition error slots and are selected subsets, not independent randomized evidence.}
\label{tab:rc50sensitivity}
\end{table*}

For the 30-trial cohort, the task-cluster 95\% interval for the skills
difference is [13.67,25.47] points. There are 339 error-resume slots without
skills and 153 with skills. Restricting to 1,378 pairs with matching
instruction, scene, and initial qpos/qvel gives a 17.71-point difference.
The 1,049 pairs that also avoid an error-resume plan in either condition
give 18.11 points. The direction persists in these subsets, although
reliability-based selection and runtime-version differences remain.

\section{Historical Astra Full Task Results}
\label{app:rc50full}
This appendix preserves the earlier \tool{gpt-6-astra} results; it does not
describe the current Astra 6.3 cohort. Each row shows retained outcomes without task skills (K0) and with adapted
skills (K2). The designated cohort has 30 trials per task, seeds 20--49;
the balanced extension has 39, seeds 20--58. Both use the Monitor,
\tool{pretrain} scenes, and the local seeded reset. The extension includes
the designated cohort.
\begin{table*}[t]
\centering\small
\caption{Historical Astra protocol: Atomic seen: all tasks in the designated cohort and balanced extension.}
\label{tab:v9atomicseen}
\begin{adjustbox}{max width=\linewidth}
\begin{tabular}{@{}lrrrrr@{}}
\toprule
Task & 30: K0 & 30: K2 & 39: K0 & 39: K2 & 39: diff. (pp) \\
\midrule
CloseBlenderLid & 21/30 & 15/30 & 28/39 & 24/39 & -10.26 \\
CloseFridge & 28/30 & 29/30 & 37/39 & 38/39 & +2.56 \\
CloseToasterOvenDoor & 18/30 & 29/30 & 21/39 & 35/39 & +35.90 \\
CoffeeSetupMug & 11/30 & 19/30 & 17/39 & 26/39 & +23.08 \\
NavigateKitchen & 27/30 & 30/30 & 35/39 & 39/39 & +10.26 \\
OpenCabinet & 28/30 & 27/30 & 37/39 & 35/39 & -5.13 \\
OpenDrawer & 11/30 & 29/30 & 15/39 & 38/39 & +58.97 \\
OpenStandMixerHead & 19/30 & 27/30 & 26/39 & 36/39 & +25.64 \\
PickPlaceCounterToCabinet & 25/30 & 25/30 & 34/39 & 34/39 & +0.00 \\
PickPlaceCounterToStove & 29/30 & 27/30 & 37/39 & 35/39 & -5.13 \\
PickPlaceDrawerToCounter & 23/30 & 30/30 & 30/39 & 39/39 & +23.08 \\
PickPlaceSinkToCounter & 30/30 & 28/30 & 39/39 & 37/39 & -5.13 \\
PickPlaceToasterToCounter & 23/30 & 29/30 & 32/39 & 38/39 & +15.38 \\
SlideDishwasherRack & 23/30 & 30/30 & 28/39 & 39/39 & +28.21 \\
TurnOffStove & 25/30 & 28/30 & 30/39 & 37/39 & +17.95 \\
TurnOnElectricKettle & 24/30 & 29/30 & 33/39 & 38/39 & +12.82 \\
TurnOnMicrowave & 27/30 & 30/30 & 36/39 & 39/39 & +7.69 \\
TurnOnSinkFaucet & 12/30 & 27/30 & 15/39 & 36/39 & +53.85 \\
\bottomrule
\end{tabular}
\end{adjustbox}
\end{table*}

\begin{table*}[t]
\centering\small
\caption{Historical Astra protocol: Composite seen: all tasks in the designated cohort and balanced extension.}
\label{tab:v9compositeseen}
\begin{adjustbox}{max width=\linewidth}
\begin{tabular}{@{}lrrrrr@{}}
\toprule
Task & 30: K0 & 30: K2 & 39: K0 & 39: K2 & 39: diff. (pp) \\
\midrule
DeliverStraw & 15/30 & 26/30 & 20/39 & 33/39 & +33.33 \\
GetToastedBread & 25/30 & 26/30 & 32/39 & 33/39 & +2.56 \\
KettleBoiling & 27/30 & 28/30 & 35/39 & 36/39 & +2.56 \\
LoadDishwasher & 13/30 & 26/30 & 15/39 & 34/39 & +48.72 \\
PackIdenticalLunches & 13/30 & 17/30 & 17/39 & 23/39 & +15.38 \\
PreSoakPan & 17/30 & 29/30 & 23/39 & 38/39 & +38.46 \\
PrepareCoffee & 24/30 & 24/30 & 31/39 & 32/39 & +2.56 \\
RinseSinkBasin & 10/30 & 27/30 & 13/39 & 36/39 & +58.97 \\
ScrubCuttingBoard & 3/30 & 29/30 & 4/39 & 37/39 & +84.62 \\
SearingMeat & 23/30 & 27/30 & 32/39 & 36/39 & +10.26 \\
SetUpCuttingStation & 26/30 & 26/30 & 30/39 & 34/39 & +10.26 \\
StackBowlsCabinet & 21/30 & 28/30 & 30/39 & 36/39 & +15.38 \\
SteamInMicrowave & 16/30 & 19/30 & 22/39 & 27/39 & +12.82 \\
StirVegetables & 19/30 & 24/30 & 24/39 & 30/39 & +15.38 \\
StoreLeftoversInBowl & 23/30 & 24/30 & 30/39 & 29/39 & -2.56 \\
WashLettuce & 6/30 & 23/30 & 10/39 & 29/39 & +48.72 \\
\bottomrule
\end{tabular}
\end{adjustbox}
\end{table*}

\begin{table*}[t]
\centering\small
\caption{Historical Astra protocol: Composite unseen: all tasks in the designated cohort and balanced extension.}
\label{tab:v9compositeunseen}
\begin{adjustbox}{max width=\linewidth}
\begin{tabular}{@{}lrrrrr@{}}
\toprule
Task & 30: K0 & 30: K2 & 39: K0 & 39: K2 & 39: diff. (pp) \\
\midrule
ArrangeBreadBasket & 23/30 & 26/30 & 31/39 & 33/39 & +5.13 \\
ArrangeTea & 18/30 & 22/30 & 24/39 & 29/39 & +12.82 \\
BreadSelection & 22/30 & 24/30 & 30/39 & 33/39 & +7.69 \\
CategorizeCondiments & 23/30 & 28/30 & 32/39 & 37/39 & +12.82 \\
CuttingToolSelection & 24/30 & 28/30 & 30/39 & 37/39 & +17.95 \\
GarnishPancake & 22/30 & 28/30 & 29/39 & 37/39 & +20.51 \\
GatherTableware & 8/30 & 27/30 & 12/39 & 34/39 & +56.41 \\
HeatKebabSandwich & 1/30 & 13/30 & 2/39 & 16/39 & +35.90 \\
MakeIceLemonade & 22/30 & 23/30 & 28/39 & 30/39 & +5.13 \\
PanTransfer & 14/30 & 18/30 & 16/39 & 26/39 & +25.64 \\
PortionHotDogs & 23/30 & 23/30 & 30/39 & 28/39 & -5.13 \\
RecycleBottlesByType & 30/30 & 29/30 & 38/39 & 38/39 & +0.00 \\
SeparateFreezerRack & 6/30 & 19/30 & 7/39 & 23/39 & +41.03 \\
WaffleReheat & 28/30 & 27/30 & 35/39 & 35/39 & +0.00 \\
WashFruitColander & 23/30 & 29/30 & 30/39 & 38/39 & +20.51 \\
WeighIngredients & 20/30 & 29/30 & 26/39 & 36/39 & +25.64 \\
\bottomrule
\end{tabular}
\end{adjustbox}
\end{table*}

\FloatBarrier

\section{Historical Coverage and Supplementary Results}
\label{app:coverage}
\begin{table*}[t]
\centering\small
\caption{Historical Astra protocol: Inventory of the supplied experiment history. Aggregate symlinks, matched subsets and reused baseline rows are not counted again. Distinct runs do not imply distinct scenes or a single shared evaluation protocol.}
\label{tab:inventoryv9}
\begin{adjustbox}{max width=\linewidth}
\begin{tabular}{@{}lrr@{}}
\toprule
Records & Batch sizes & Distinct total \\
\midrule
Native HexaShell (tool pilot / no skills / skills) & 8 / 32 / 80 & 120 \\
Native nohome & 160 & 160 \\
Contact hybrid unseen (pilot / batch) & 16 / 160 & 176 \\
Contact hybrid RC50 (no skills / skills) & 500 / 500 & 1,000 \\
Selected-five skills pilot (new runs only) & 50 & 50 \\
Earlier Monitor unseen pilot & 160 & 160 \\
Current Monitor source batches (K0 / K2) & 1,980 / 2,321 & 4,301 \\
Archived PyRUA pilots & 8 / 16 & 24 \\
Total distinct result records &  & 5,991 \\
\bottomrule
\end{tabular}
\end{adjustbox}
\end{table*}

The December 1 recheck resolves aggregate symlinks to source episodes.
Reused baseline rows and alternate views are counted once. Repeated
task/seed executions in different batches remain distinct runs, not
independent scenes. The 4,301-record Monitor source batches include the
3,000-record designated view. All its result hashes are unchanged from
the November 30 snapshot.

\begin{table*}[t]
\centering\small
\caption{Historical Astra protocol: All available Monitor source records, including residual error outcomes. Different coverage makes these descriptive totals, not a paired comparison.}
\label{tab:availablev9}
\begin{adjustbox}{max width=\linewidth}
\begin{tabular}{@{}lrrrr@{}}
\toprule
Condition & Successes/trials (percent) & Trials/task & Gateway errors & Unknown ends \\
\midrule
No skills & 1,318/1,980 (66.57) & 39--40 & 2 & 5 \\
Adapted skills & 1,983/2,321 (85.44) & 46--47 & 5 & 5 \\
\bottomrule
\end{tabular}
\end{adjustbox}
\end{table*}

Without skills, all tasks cover seeds 20--58 and 30 tasks additionally
have seed 59. With skills, all tasks cover seeds 20--65 and 21 tasks
additionally have seed 66. The available-record rates are descriptive:
unequal coverage is not a balanced experimental comparison. Residual
service-error and unknown-end records remain in the denominator as recorded
failures. Some interrupted records have incomplete or absent trajectories;
these counts are result-file coverage, not a claim of completed physical
execution in every slot. The balanced 39-trial comparison excludes neither
its two no-skills nor its four skills-enabled gateway-error outcomes.

\begin{table*}[t]
\centering\small
\caption{Historical Astra protocol: Monitor process statistics for balanced coverage. The 30/39-trial cohorts have 1,500/1,950 outcomes per condition. All means include failures.}
\label{tab:extendedprocess}
\begin{adjustbox}{max width=\linewidth}
\begin{tabular}{@{}lrrrr@{}}
\toprule
Metric & 30: K0 & 30: K2 & 39: K0 & 39: K2 \\
\midrule
Tool calls & 158,762 & 149,608 & 207,846 & 192,487 \\
Monitor checks & 6,731 & 6,211 & 8,818 & 8,076 \\
Mean control steps & 1,194.41 & 1,061.62 & 1,189.77 & 1,059.95 \\
Mean episode seconds & 467.65 & 403.56 & 464.85 & 392.70 \\
Mean planner input tokens & 1,128,114.77 & 978,712.13 & 1,123,032.69 & 972,786.50 \\
Mean planner output tokens & 6,420.80 & 5,291.77 & 6,400.64 & 5,255.76 \\
\bottomrule
\end{tabular}
\end{adjustbox}
\end{table*}

The process audit separates tool calls, applied control steps, neural
policy actions, and explicit gripper completion. Means include failures;
Monitor latency is contained within tool/episode latency. Positive checks
are not independent physical-success labels.

The extension contains 400,333 public tool calls and 16,894 Monitor checks,
with no control-step accounting discrepancies. Among successful composite
trajectories, 764/768 without skills and 1,029/1,033 with skills contain an
executed geometry--VLA--geometry sequence. Matching actual initial states
and task metadata retains 1,785 pairs, with 1,205 successes without skills
and 1,524 with skills (a 17.87-point difference). The task-cluster interval
for the full extension's difference is [13.90,25.13] points. The matched
no-error-resume subset remains the same 1,049 pairs as in the designated
cohort; it adds no independent sensitivity evidence.

\paragraph{Historical coverage.}
The historical full-RC50 skills study covers all 50 tasks and supplies
the earlier comparison in Table~\ref{tab:existingskills}. Small native
reproductions, selected-task pilots, and the local \tool{home} study are
listed only to account for the archive; they are not evidence for the
paper's performance or efficiency claims.

\paragraph{Run provenance.}
The initial Monitor source archives match at SHA-256 prefix
\tool{891ffc10eb7e2a47}, nominal base commit \tool{8a4dd45} plus saved
working-tree changes. Resume versions add service retry and error-handling
behavior while retaining the active task prompts and skills. The GitLab
documentation HEAD \tool{f7c6429} is not substituted for these snapshots.
Error records were replaced without a complete backup of old attempts.
The audit preserves final outcomes, recorded attempts, state hashes, and
source identities, but cannot reconstruct all first-attempt costs.
Saved service identifiers name the planner/Monitor API alias and the XR1
executor, without a verified mapping to immutable remote model revisions.
The results characterize these recorded deployments rather than an independently
reconstructed model serving stack.

\section{Historical Token Accounting}
\label{app:tokencost}
\begin{table*}[t]
\centering\small
\begin{adjustbox}{max width=\linewidth}
\begin{tabular}{@{}lrrrr@{}}
\toprule
Stratum & $N$ (K0 / K2) & Input (k) & Output (k) & Planner turns \\
\midrule
Atomic seen & 540 / 540 & 384.2 / 322.5 & 3.3 / 2.7 & 16.76 / 13.55 \\
Composite seen & 480 / 480 & 1,500.5 / 1,280.1 & 7.9 / 6.4 & 47.39 / 39.91 \\
Composite unseen & 480 / 480 & 1,592.6 / 1,415.6 & 8.4 / 7.1 & 48.25 / 42.85 \\
Successful outcomes & 992 / 1,284 & 851.8 / 872.3 & 4.9 / 4.6 & 29.96 / 28.87 \\
Failed outcomes & 508 / 216 & 1,667.7 / 1,611.1 & 9.3 / 9.5 & 49.69 / 46.18 \\
\bottomrule
\end{tabular}
\end{adjustbox}
\caption{Historical Astra protocol: Planner cost by task group and final outcome in the designated 30-trial cohort. Each pair is K0 / K2 (no task skills / adapted skills); token means are in thousands per episode. The three task rows partition the cohort; the two outcome rows provide a separate partition. Outcome-conditioned groups contain different episodes, so their differences are descriptive.}
\label{tab:tokenstrata}
\end{table*}

\begin{table*}[t]
\centering\small
\begin{adjustbox}{max width=\linewidth}
\begin{tabular}{@{}llrrrr@{}}
\toprule
Coverage & Skills & $N$ & Input (k) & Output (k) & Cached (k) \\
\midrule
30 per task & None & 1,500 & 1,138.69 & 7.63 & 483.92 \\
30 per task & Adapted & 1,500 & 988.45 & 6.41 & 432.85 \\
All saved & None & 1,980 & 1,125.10 & 7.57 & 479.86 \\
All saved & Adapted & 2,321 & 974.46 & 6.35 & 429.39 \\
\bottomrule
\end{tabular}
\end{adjustbox}
\caption{Historical Astra protocol: Combined planner and reported Monitor tokens in the current hybrid. Means are in thousands per retained record; cached input is a subset of input. The main cohort has 30 trials per task. All-saved rows have unequal coverage and 11 / 12 Monitor events missing usage. These overlapping scopes are reported separately; the all-saved rows are not a balanced skills comparison or a complete bill.}
\label{tab:tokencohorts}
\end{table*}

Input tokens are summed across the recorded API requests of an episode;
they are not the size of a single context or a count of unique content.
Output follows the reported completion-token field, without adding reasoning
tokens again. Cache fractions divide summed cached input by summed input.
Monitor usage is collected separately from its event records and added once.

Table~\ref{tab:tokencohorts} distinguishes the designated balanced cohort
from all 4,301 saved outcomes. The latter gives 1,132,667 and 980,806
reported total tokens per record without and with skills, respectively;
unequal task/seed coverage prevents using those means as the main balanced
comparison. There are 11 and 12 Monitor events with missing usage in these
source batches. Their unreported consumption is not estimated, and neither
these totals nor the main cohort recover overwritten attempts.

For the native reference, HexaShell reports 2,711 versus 740 reasoning
tokens and 543 versus 510 seconds per RoboCasa episode with skills at
\tool{xhigh} versus \tool{high}~\citep[Appendix I.5]{gao2026hexashell}.
These partial metrics do not specify total input, output, or cached usage
for both skill conditions. A standalone VLA's lack of planner API tokens
likewise does not imply zero inference cost.

\FloatBarrier
\section{Authors and Correspondence}
\label{app:authors}

Huacong Xu, Guang Qi, Haobo Tan, Yunyi Ding, Lihong Wu, Shumeng Xia, Yuxuan Xi, Yitong Li\textsuperscript{*}.

\noindent ZIONEER Robotics CO., LTD

\noindent\textsuperscript{*}Corresponding author.

\end{document}